\PassOptionsToPackage{normalem}{ulem}
\documentclass[]{sensenova}

\definecolor{sensepurple}{HTML}{1565C0}

\input{mmstyles.sty}

\usepackage[utf8]{inputenc}
\usepackage[T1]{fontenc}
\usepackage{url}
\usepackage{tabularx}
\usepackage{capt-of}
\usepackage{algorithm}
\usepackage[noend]{algpseudocode}
\usepackage{tikz,pgfplots}
\usetikzlibrary{arrows.meta}
\pgfplotsset{compat=1.16}
\usepgfplotslibrary{groupplots,fillbetween}

\definecolor{oursrow}{HTML}{E6F4EA}
\definecolor{rowblue}{RGB}{220, 230, 242}
\newcommand{\sd}[1]{\,{\scriptsize$\pm$#1}}
\newcolumntype{P}[1]{>{\raggedright\arraybackslash}p{#1}}

\title{\textbf{What to Trust, What to Learn: A Grounded Learning\\Curriculum for Self-Evolving Large Multimodal Models}}
\newcommand{\authornames}{Ritesh Thawkar, Sara Ghaboura, Omkar Thawakar, Salman Khan, Fahad Shahbaz Khan, Jorma Laaksonen, Rao Muhammad Anwer}
\newcommand{\profile}[3]{\href{https://openreview.net/profile?id=~#1}{\textcolor{black}{\textbf{#2}}}$^{#3}$}
\author{%
  \normalfont
  \profile{Ritesh_Thawkar1}{Ritesh Thawkar}{1,*,\dagger}, \profile{Sara_Ghaboura1}{Sara Ghaboura}{1,*}, \profile{Omkar_Thawakar1}{Omkar Thawakar}{1}, \profile{Salman_Khan4}{Salman Khan}{1},\\
  \profile{Fahad_Shahbaz_Khan1}{Fahad Shahbaz Khan}{1,2}, \profile{Jorma_Laaksonen2}{Jorma Laaksonen}{3}, \profile{Rao_Muhammad_Anwer2}{Rao Muhammad Anwer}{1}%
}
\affiliation[1]{\href{https://mbzuai.ac.ae/}{\textcolor{black}{Mohamed bin Zayed University of Artificial Intelligence}}, UAE\\\hspace{-1em}}
\affiliation[2]{\href{https://liu.se/en}{\textcolor{black}{Link\"oping University}}, Sweden}
\affiliation[3]{\href{https://www.aalto.fi/}{\textcolor{black}{Aalto University}}, Finland}
\contribution[*]{Equal contribution}
\contribution[\dagger]{Corresponding author (\email{Ritesh.Thawkar@mbzuai.ac.ae})}

\hypersetup{
  pdftitle={What to Trust, What to Learn: A Grounded Learning Curriculum for Self-Evolving Large Multimodal Models},
  pdfauthor={\authornames}
}

\abstract{%
  In the self-evolving paradigm of large multimodal models, a Proposer and a Solver derived from a shared backbone cooperate in a closed training loop: the Proposer generates questions from visual input, and the Solver's most frequent answer is treated as a self-defined ``golden label''. This avoids human labels but raises a fundamental question: \textbf{how is self-evolution steered, and can its self-rewarding signal be trusted?} We identify two failure modes: \emph{Proposer bias}, where question rewards favor invalid or unhelpful tasks, and \emph{Solver bias}, where agreement-based supervision reinforces shared errors as self-generated ground truth. Across seven checkpoints on POPE and HallusionBench, unanimous errors account for 14.5\% to 76.7\% of wrong majority answers, while entropy-targeted question rewards can further increase invalid questions. We propose \textbf{a grounded learning curriculum} that separates what to trust from what to learn. A frozen detector grounds candidate questions in visual evidence and constructs supported answer sets in place of Solver consensus. The Solver learns from the full supported set, while the Proposer earns credit only when matched trial updates yield greater Solver progress on separate probe images. No task-specific question-answer labels, teacher model, or answer judge are used, preserving the self-evolving setting while grounding its signals in visual evidence. On eleven standard benchmarks, our curriculum raises Qwen3.5-9B's average accuracy from 75.58\% to 78.61\%, with the largest gains on CV-Bench ($+4.85$) and MMBench ($+4.80$). The same curriculum improves Qwen2.5-VL-7B and Qwen3-VL-8B, with average gains of $+2.88$ and $+2.60$ points, respectively, showing consistent gains across backbones. Most of the performance gain comes from the evidence-grounded targets, which outperform majority-vote targets by 2.43 points, while a learned Proposer adds a smaller but consistent 1.30-point gain over a frozen one (95\% CI [0.80, 1.80]).
  \par\vspace{3mm}%
  {\centering\small
    \href{https://mbzuai-oryx.github.io/Grounded-Self-Evolving-Curriculum/}{\raisebox{-1.5pt}{\includegraphics[height=10.5pt]{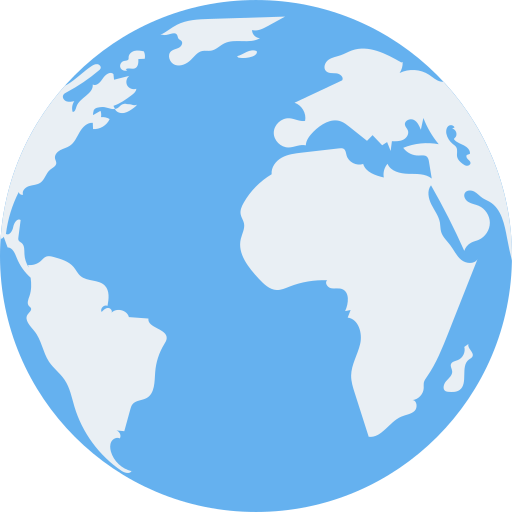}}\hspace{4pt}\textbf{Project Page}}%
    \hspace{2.2em}%
    \href{https://github.com/mbzuai-oryx/Grounded-Self-Evolving-Curriculum}{\raisebox{-1.8pt}{\includegraphics[height=10.5pt]{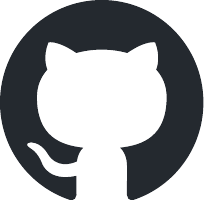}}\hspace{4pt}\textbf{Code}}%
  \par}%
}

\begin{document}
\maketitle
\section{Introduction}
\label{sec:introduction}
\begin{figure}[t]
    \centering
    \includegraphics[width=\linewidth]{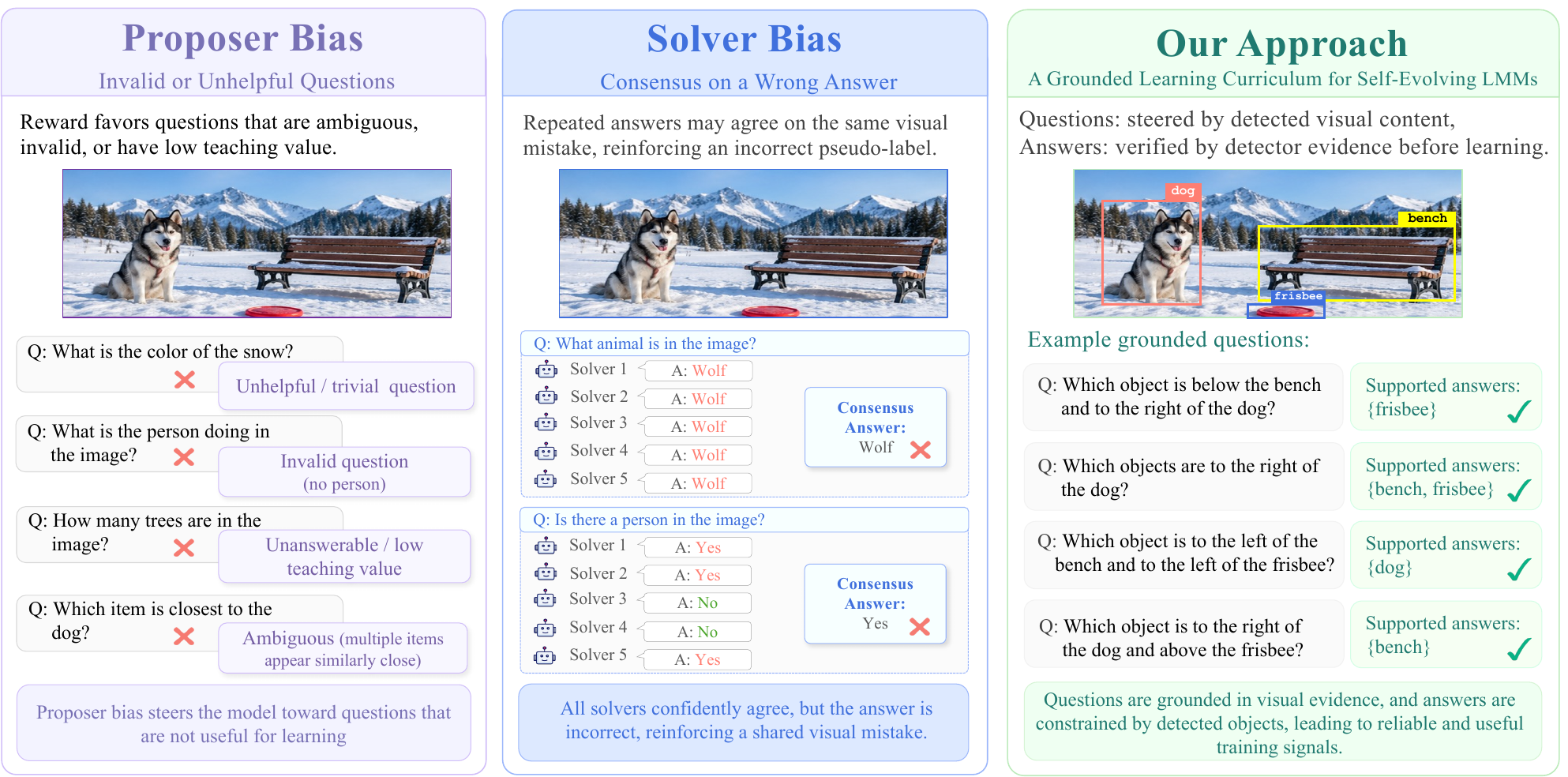}
    \caption{\textbf{Overview of self-evolving failure modes and our grounded learning curriculum.} \textbf{Left (Proposer bias):} Uncertainty-based rewards can favor trivial, ambiguous, or invalid questions with low teaching value. \textbf{Center (Solver bias):} Repeated Solver samples often agree on the same visual mistake, causing majority-vote supervision to reinforce incorrect pseudo-labels. \textbf{Right (Our approach):} Our curriculum grounds candidate questions in detected visual evidence and trains the Solver on detector-supported answer sets while crediting the Proposer by measured progress.}
    \label{fig:teaser}
\end{figure}

Self-evolving multimodal models aim to improve their capabilities without annotations. One backbone plays two roles: a \emph{Proposer} asks questions about unlabeled images, and a \emph{Solver} learns to answer them \citep{evolmm2025,he2025visplay}. The loop needs two signals that no annotator provides: which answers are correct and which questions are worth teaching. 
Current methods take both signals from the Solver itself. The answer that most responses agree on becomes the training label, and questions on which the samples disagree are rewarded as usefully hard \citep{huang2025rzero}.

This design assumes that agreement tracks correctness and that uncertainty tracks teaching value, yet neither holds reliably. In text, R-Zero's majority-vote labels fall from 79\% to 63\% correct against GPT-4o answers over three iterations as its questions grow harder, while its Solver keeps training on them \citep{huang2025rzero}. We find the same failure in vision (Figure~\ref{fig:teaser}). Following EvoLMM's protocol \citep{evolmm2025}, we draw five answers per question over seven checkpoints on POPE \citep{li2023pope} and HallusionBench \citep{guan2024hallusionbench}. When the majority answer is wrong, all five agree on it in 14.5\% to 76.7\% of cases. These unanimous errors look maximally reliable, so agreement-based training rewards them, a failure we call \emph{Solver bias} (Section~\ref{sec:solver}). The question signal fails differently: an invalid or ambiguous question also produces disagreement, and training a Proposer on an entropy reward raises the share of invalid questions from 20.8\% to 36.5\% on synthetic scenes with checkable answers (Section~\ref{sec:proposer}), which we call \emph{Proposer bias}. Both failures come from asking the Solver's own answers to do two jobs. Our \emph{grounded learning curriculum} separates them: it takes \emph{what to trust} from the visual evidence of a frozen detector, which can flag a unanimous error that no vote count can, and \emph{what to learn} from measured progress, with no task-specific question-answer labels, teacher model or answer judge.

\textbf{What to trust.} A frozen object detector locates the objects in each image, and a fixed compiler turns these detections into spatial questions such as ``Which object is entirely to the left of the chair and above the table?'' Every category whose boxes satisfy both relations enters the \emph{supported answer set}, and the Solver, which sees only the image and the question, learns to raise the total probability of this set rather than commit to one arbitrary answer. 

\textbf{What to learn.} We briefly train two copies of the current Solver on two candidate question batches and credit the Proposer for the batch that improves the Solver more on separate probe images. At inference, only the Solver runs, without the detector.

We instantiate the curriculum with an RT-DETRv2 detector \citep{lv2024rtdetrv2} and Qwen3.5-9B on natural images and
validate it on five further models. Training uses no question-answer annotations, but the detector is pretrained with
supervision, and about 11\% of its supported claims are false under COCO annotations (Section~\ref{sec:analysis}). \textbf{Our contributions are:}

\begin{itemize}
\item \textbf{Diagnosing the two biases.} We show that no score computed only from vote counts can separate a unanimous error from a unanimous success, that such errors are common across model families, and that entropy rewards increase invalid question generation (Section~\ref{sec:bias}).
\item \textbf{A grounded learning curriculum.} The Solver learns detector-supported answer sets instead of its own
agreement, and the Proposer, choosing among verified questions, is credited for the progress they produce, so an
invalid or ambiguous question cannot earn credit by confusing the Solver (Section~\ref{sec:method}).
\item \textbf{Evidence, not agreement, drives the Solver's gain.} On the same questions, evidence targets improve the
eleven-benchmark average by $2.43$ points more than majority-vote labels, which repeat every confident error of the
base model (Section~\ref{sec:ablation}).
\item \textbf{Learning what to teach adds a smaller further gain.} A progress-credited Proposer improves the
eleven-benchmark average over a frozen Proposer by $1.30$ points (95\% CI $[0.80,1.80]$) and over an entropy-credited one by $1.40$ points,
with gains where the taught skill applies (Section~\ref{sec:experiments}). The evidence targets account for most of the improvement.
\end{itemize}

\section{Related Work}
\label{sec:related_work}
Self-evolving methods differ mostly in where their training signal gets its correctness, so we group prior work by
that source, from signals the model produces for itself to evidence from outside it.

\paragraph{Agreement and uncertainty.}
R-Zero trains a text challenger and solver, rewarding questions on which the solver is uncertain and labeling answers
by majority vote \citep{huang2025rzero}. EvoLMM brings this loop to images with a continuous entropy-targeted proposal
reward \citep{evolmm2025}, while VisPlay combines majority-frequency difficulty with diversity penalties and GRPO
\citep{he2025visplay}. Active Zero also learns which images to acquire based on vote consensus \citep{he2026activezero}, and iReasoner rewards agreement on intermediate steps~\citep{sunil2026ireasoner}. MM-Zero, meanwhile, keeps majority-derived labels for hard questions \citep{li2026mmzero}. Across these approaches, supervision is primarily derived from the model's own responses rather than independently grounded evidence. Vision-Zero is an exception: players vote on which of them saw an edited copy of the image, so the reward is known by construction \citep{wang2026visionzero}, but the model learns to spot edits rather than to answer questions about unedited images. Our Solver never trains on agreement, learning instead from detector-supported answer sets, while our Proposer is credited for measured progress rather than uncertainty, selecting from fixed, detector-supported menus that make it less expressive, so we compare learned and frozen selection directly. 

\paragraph{Self-judging.}
RISE uses the current Solver as its own supervisor \citep{xu2026rise}. CoVerRL trains answering, verification and correction in one policy \citep{pan2026coverrl}. \emph{When Models Judge Themselves} freezes the initial model as judge, and SeeQ uses it
to rewrite and filter questions \citep{wu2026judge,liang2026questioner}. J-Zero \citep{chu2026jzero} and Agent0-VL \citep{liu2025agent0vl} instead start from an external reward model and a teacher-assisted cold start, respectively. A judge that shares the Solver's backbone can share its visual mistakes, which are exactly the unanimous errors we measure in Section~\ref{sec:solver}. This is a risk rather than a demonstrated failure. Our targets come from a perception model with separate weights, whose errors need not match the Solver's but still occur.

\paragraph{Consistency across views.}
VISE combines geometric consistency with self-judged visibility \citep{venkatraman2026vise}. S$^2$VOPD distills a clean-image teacher into a degraded-image student \citep{li2026s2vopd}, CVPD distills from informative crops and ghost views
\citep{venkatraman2026cvpd}, and TTIQ rewards image-question dependence and
confidence \citep{he2026ttiq}. These methods report broad benchmark gains, but consistency alone cannot distinguish a shared error from a correct prediction. We instead study a narrower setting where detector evidence can check answers. 

\paragraph{Structured evidence and executable tasks.}
GQA builds questions from annotated scene graphs, SpatialVLM and SpatialRGPT derive spatial supervision from pretrained perception,
and Pseudo-Q generates region-query pairs from detector outputs \citep{hudson2019gqa,chen2024spatialvlm,cheng2024spatialrgpt,jiang2022pseudoq}.
SpatialEvo co-trains a questioner and solver with geometric checks from 3D annotations \citep{li2026spatialevo}, and
Absolute Zero and EVE verify constructed tasks by execution \citep{zhao2025absolutezero,heng2026eve}. We share the
premise that structure can verify an answer, but ground that structure in a detector over unlabeled natural images and learn which questions to teach. Like SpatialVLM, we inherit supervision from the perception model, so evidence accuracy tracks detection quality.

\paragraph{Progress credit and answer sets.}
Learning progress is an established signal for curriculum design \citep{graves2017curriculum}: Learning by Asking 
selects visual questions by past accuracy gains \citep{misra2018asking}, and SOAR, SEAL, INFUSER and LESS reward or select
data by post-update performance or optimizer-aware influence against reference examples
\citep{sundaram2026soar,zweiger2025seal,chen2026infuser,xia2024less}. We keep this idea but measure progress on held-out probe
images against evidence-supported targets. Training on a candidate answer set follows partial-label learning
\citep{feng2020partial}, whose guarantees assume the set contains the true label, whereas ours can be incomplete or wrong.
Table~\ref{tab:method_comparison} (Appendix~\ref{app:related_implementations}) contrasts the closest mechanisms.

\section{Why Self-Evolving Signals Fail}
\label{sec:bias}
\label{sec:setting}

For an image $I$, a Proposer $\pi_\phi$ selects a question $q$ and a Solver
$p_\theta$ answers it. Agreement-based methods take both training signals from
the histogram ${h(a)=N^{-1}\sum_{i=1}^N\mathbf 1[a_i=a]}$ of $N$ sampled answers $a_1,\dots,a_N \sim p_\theta(\cdot \mid I, q)$:
the modal answer ${\hat a=\arg\max_a h(a)}$ becomes the label, and a function of
$h$, such as its entropy, rewards the Proposer. We call a mismatch between agreement and answer correctness \emph{Solver bias}, and a mismatch between proposal reward
and a question's validity or teaching value (the improvement it produces in the
Solver on other images) \emph{Proposer bias}.

\subsection{Solver bias: agreement cannot certify its own labels}
\label{sec:solver}
\paragraph{Vote counts cannot flag unanimous errors.}
Any score computed only from vote counts gives two unanimous questions the same
value whether the shared answer is right or wrong, so its tie-aware AUC for
separating unanimous errors from unanimous successes is exactly $1/2$. This
covers majority voting, consensus-fraction rewards and entropy, but not
verifiers that use the answer's identity or other evidence from the image.

\paragraph{Such errors are common.}
In a \emph{unanimous error}, all $N=5$ answers parse, agree and are wrong.
Across seven checkpoints from Qwen2.5-VL, Qwen3.5, InternVL3.5 and
LLaVA-OneVision on POPE and HallusionBench
\citep{qwen25vl2025,qwen35,internvl35,llavaonevision,li2023pope,guan2024hallusionbench},
unanimous errors make up 14.5\% to 76.7\% of wrong majority answers
(Figure~\ref{fig:bias-evidence}a, Appendix~\ref{app:prevalence}). Conversely, on
our 1{,}839 in-domain questions (Section~\ref{sec:setup}), 69 of the 454 unanimous
Qwen3.5-9B answers (15.2\%) are wrong. VisPlay reports the resulting
drift: its majority-vote pseudo-labels fall from 72\% to 61\% accuracy over three
iterations \citep{he2025visplay}.
\definecolor{bePope}{HTML}{9CB7FA}
\definecolor{beHall}{HTML}{D1BFF9}
\providecommand{\besd}[1]{{\scriptsize$\pm$#1}}
\providecommand{\behead}[1]{{\renewcommand{\arraystretch}{1}\begin{tabular}[c]{@{}c@{}}#1\end{tabular}}}
\begin{figure}[t]
\centering
\begin{minipage}[t]{0.393\linewidth}
\vspace{0pt}\centering
{\footnotesize\textbf{(a) Solver bias: unanimous errors}}\par\vspace{2pt}
\begin{tikzpicture}
\begin{axis}[
  /pgf/number format/assume math mode=true,   % numbers in the text font (Times), like every other chart
  xbar, width=0.87\linewidth, height=5.2cm, bar width=4pt, xmin=0, xmax=96,
  xtick={0,20,40,60,80}, xmajorgrids, grid style={black!10},
  axis y line*=left, axis x line*=bottom, enlarge y limits=0.08,
  xlabel={\% of wrong majority answers}, xlabel style={font=\scriptsize, yshift=3pt},
  symbolic y coords={LLaVA-OV-7B,InternVL3.5-8B,Qwen3.5-27B,Qwen3.5-4B,Qwen2.5-VL-32B,Qwen2.5-VL-7B,Qwen2.5-VL-3B},
  ytick=data, y tick label style={font=\scriptsize}, x tick label style={font=\scriptsize},
  nodes near coords={\pgfmathprintnumber[fixed,precision=1,fixed zerofill,assume math mode=true]{\pgfplotspointmeta}},
  nodes near coords style={font=\scriptsize, xshift=-1pt}, point meta=x,
  legend style={at={(0.5,1.01)}, anchor=south, draw=none, font=\scriptsize, legend columns=2,
                /tikz/every even column/.append style={column sep=8pt}}, reverse legend,
  legend image code/.code={\draw[#1, draw=none] (0cm,-0.08cm) rectangle (0.22cm,0.1cm);},
]
\addplot[fill=beHall, draw=none] coordinates {(14.5455,Qwen2.5-VL-3B) (37.6238,Qwen2.5-VL-7B) (51.7510,Qwen2.5-VL-32B) (36.4035,Qwen3.5-4B) (42.2680,Qwen3.5-27B) (62.5498,InternVL3.5-8B) (32.8395,LLaVA-OV-7B)};
\addplot[fill=bePope, draw=none] coordinates {(41.7840,Qwen2.5-VL-3B) (58.8889,Qwen2.5-VL-7B) (76.7123,Qwen2.5-VL-32B) (50.2959,Qwen3.5-4B) (51.2658,Qwen3.5-27B) (65.9091,InternVL3.5-8B) (34.7561,LLaVA-OV-7B)};
\legend{HallusionBench, POPE}
\end{axis}
\end{tikzpicture}
\end{minipage}\hfill
\begin{minipage}[t]{0.592\linewidth}
\vspace{0pt}\centering
{\footnotesize\textbf{(b) Proposer bias: invalid questions}}\par\vspace{3pt}
\footnotesize
\setlength{\tabcolsep}{3.1pt}
\renewcommand{\arraystretch}{1.413}
\begin{tabular}{@{}l c r@{\,}l r@{\,}l r@{\,}l@{}}
\toprule
 & \behead{Untrained\\reference} & \multicolumn{2}{c}{Entropy}
   & \multicolumn{2}{c}{\behead{Gated\\entropy}} & \multicolumn{2}{c}{\behead{Validity\\only}} \\
\midrule
Invalid $\downarrow$ & 20.83 & 36.46 & {\color{green!60!black}{\besd{2.08}}} & 18.75 & {\color{green!60!black}{\besd{6.51}}} & \textbf{0.35} & {\color{green!60!black}{\besd{0.60}}} \\

Malformed $\downarrow$ & \phantom{0}4.17 &  4.86 & {\color{green!60!black}\besd{1.59}} &  4.86 & {\color{green!60!black}\besd{2.62}} & \textbf{0.35} & {\color{green!60!black}\besd{0.60}} \\

Semantic $\downarrow$ & 16.67 & 31.60 & {\color{green!60!black}\besd{1.59}} & 13.89 & {\color{green!60!black}\besd{6.10}} & \textbf{0.00} & {\color{green!60!black}\besd{0.00}} \\

Unique valid $\uparrow$   & 45.83 & 39.93 & {\color{green!60!black}\besd{1.59}} & \textbf{47.57} & {\color{green!60!black}\besd{3.35}} & 43.40 & {\color{green!60!black}\besd{2.62}} \\

Difficult $\uparrow$   & 27.08 & 24.31 & {\color{green!60!black}\besd{2.62}} & \textbf{28.12} & {\color{green!60!black}\besd{2.08}} & 24.65 & {\color{green!60!black}\besd{1.59}} \\
Empty pools $\downarrow$ & \phantom{0}4.17 & 18.06 & {\color{green!60!black}{\besd{2.41}}} & 1.39 & {\color{green!60!black}{\besd{2.41}}} & \textbf{0.00} & {\color{green!60!black}{\besd{0.00}}} \\
\midrule
\multicolumn{8}{@{}l}{Mean entropy reward during training: invalid 0.56, valid 0.26} \\
\bottomrule
\end{tabular}
\end{minipage}
\caption{\textbf{Empirical evidence of Solver bias and Proposer bias.} \textbf{(a)~Solver bias:} Share of wrong majority answers on which all five sampled Solver responses agree across seven checkpoints on POPE and HallusionBench (counts in Table~\ref{tab:prevalence}), showing that unanimous errors are widespread across model families and scales. \textbf{(b)~Proposer bias:} Distribution (\%) of questions generated by a Qwen3.5-4B Proposer on held-out synthetic scenes after 64 updates under each reward (mean $\pm$ SD over three seeds, with one run for the untrained reference). Entropy training increases invalid questions from 20.83\% to 36.46\%, whereas validity gating reduces invalidity to 18.75\%. Best values per row are in bold, and row definitions are provided in Appendix~\ref{app:proposer}.}
\label{fig:bias-evidence}
\end{figure}

\paragraph{Some estimators reinforce unanimous errors.}
GRPO's group-centered advantage is zero for a flat reward \citep{deepseekmath2024},
but the examined EvoLMM update \citep{evolmm2025} scores
$s_i=h(a_i)^{0.7}(1-0.1\ell_i)$, where $\ell_i$ is the answer length, against an exponential running baseline with decay $\rho\in(0,1)$. Thus, a constant reward $s_i\equiv s$
maintains a positive advantage while it exceeds the baseline:
\begin{equation}
 A_i=s_i-b_i,\quad b_{i+1}=\rho b_i+(1-\rho)s_i
 \quad\Longrightarrow\quad A_i=\rho^i(s-b_0)>0\ \ \text{for } s_i\equiv s>b_0,
 \label{eq:ema-constant}
\end{equation}
and reinforces a unanimous answer, whether or not it is correct. In controlled
single updates (Qwen3-VL-8B, three seeds), agreement-GRPO on four wrong answers
and one correct one raises the wrong-minus-correct margin by $7.94\pm0.12$ nats
more than a shuffled-reward placebo, and a running-baseline update on strict POPE
errors raises it by $7.16\pm0.03$ nats although no decoded answer changes
(Appendix~\ref{app:updates}). Section~\ref{sec:ablation} measures the accuracy cost of
continued training.

\subsection{Proposer bias: disagreement is not teaching value}
\label{sec:proposer}
\label{sec:learned-proposer}
\paragraph{Entropy does not measure validity.}
EvoLMM rewards questions whose answer entropy
$\widehat H_N=-\sum_a h(a)\log h(a)$ is intermediate,
${\widehat R_N=\exp[-(\widehat H_N-0.9)^2/(2\cdot0.35^2)]}$. A valid hard
question, an invalid premise, several acceptable answers, and a plain Solver error
can all produce the same answer distribution. With five samples, the entropy reward
pays questions with the most scattered answers 5.5 times their expected value under the true answer distribution
(Appendix~\ref{app:entropy}).

\paragraph{Entropy training raises invalidity.}
On rendered scenes where validity is known exactly (a valid question parses and
has exactly one answer), training a Qwen3.5-4B Proposer on this reward for 64
updates raises the share of invalid questions on 24 held-out scenes from 20.8\%
to 36.5\%, almost all due to semantic errors, while gating the reward on
validity lowers it to 18.8\% (Figure~\ref{fig:bias-evidence}b, three seeds,
Appendix~\ref{app:proposer}). This synthetic evidence shows the risk, not its size on photos:
the seeds share evaluation scenes and were replicated after the first result was
inspected.

\section{Method: Grounded Learning Curriculum}
\label{sec:method}
\begin{figure}[!t]
    \centering
    \includegraphics[width=0.98\linewidth, trim=2 84 7 0, clip]{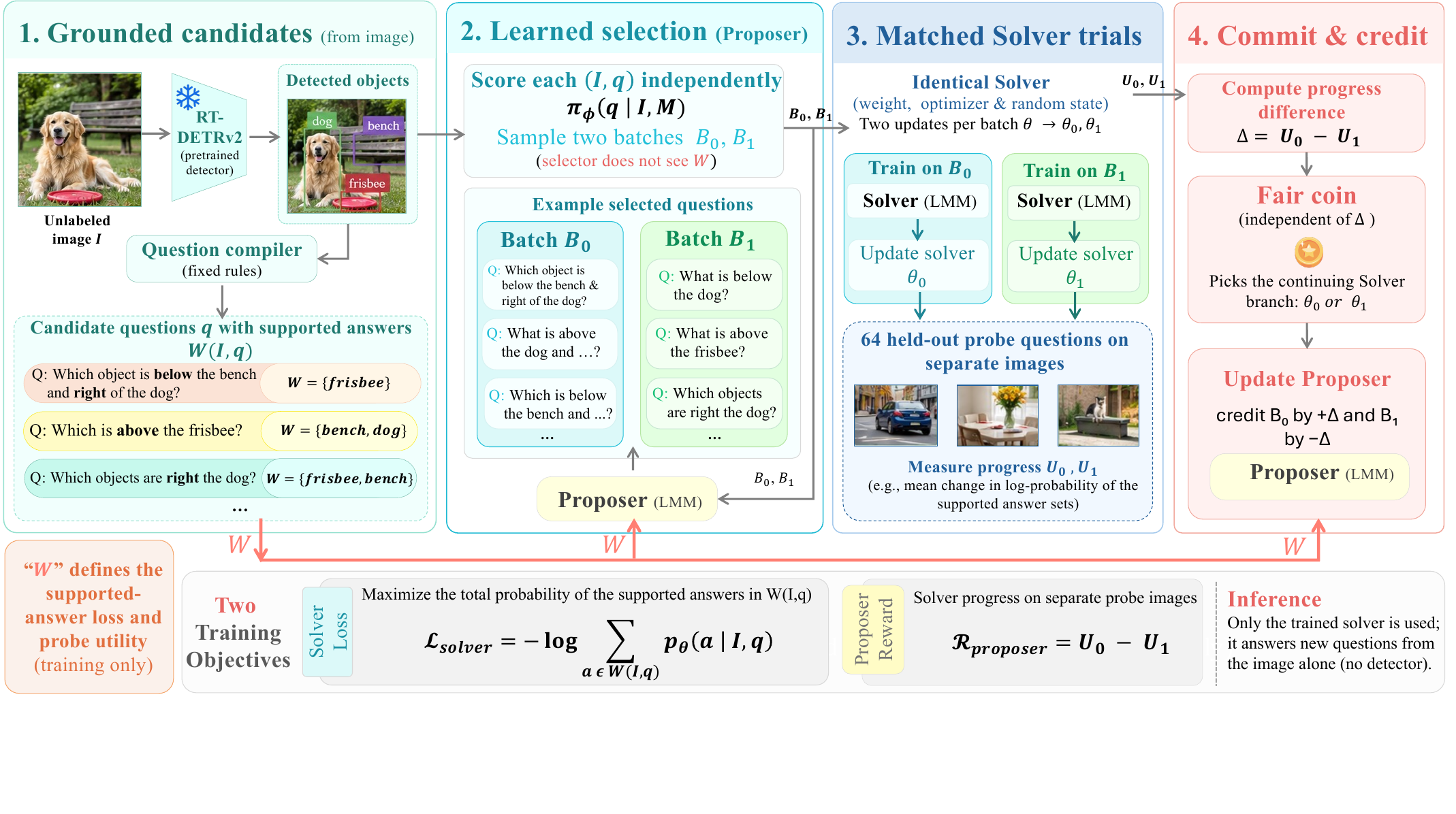}
    \vspace{-4pt}
    \caption{\textbf{Overview of the grounded learning curriculum.} \textbf{(1)}~A frozen RT-DETRv2 detector identifies
    objects in an unlabeled image $I$, and a fixed compiler constructs candidate questions $q$ with
    detector-supported answer sets $W(I,q)$. \textbf{(2)}~The Proposer $\pi_\phi$ scores each candidate from the
    image and question alone, without seeing $W$, and samples two batches $B_0,B_1$. \textbf{(3)}~Two identical Solver
    copies take two updates on their respective batch, and $U_0,U_1$ measure the resulting gain in supported-set log-probability
    on separate probe images. \textbf{(4)}~The Proposer is credited with $\Delta=U_0-U_1$, while an independent fair
    coin picks the continuing Solver branch. \textbf{Bottom:} The Solver maximizes the total probability of answers in
    $W$, which is used only during training while the Solver runs alone at inference.}
    \label{fig:method}
\end{figure}

Our curriculum separates the two decisions that agreement conflates.
\emph{What to trust} comes from visual evidence: a frozen detector supplies a
set of supported answers, which becomes the Solver's target. \emph{What to
learn} comes from measured progress: the Proposer is credited by how much a
question batch improves the Solver on separate probe images.
Figure~\ref{fig:method} shows the loop.

\subsection{Questions with positive visual evidence}
For each unlabeled image $I$, a frozen RT-DETRv2 detector
\citep{lv2024rtdetrv2} returns object categories and boxes, and a
deterministic compiler builds questions from a relational grammar. Each
question asks for the category of an object that satisfies two relations, one horizontal and one vertical, to
one or two named anchors, for example, an object entirely left of the chair and above the
table, where both relations must hold for the \emph{same} object. The compiler
checks the relations against the detections and collects every category with
a complete witness (a detected box that satisfies both relations) into the supported set $W(I,q)$. Questions without support
are dropped, and questions with several supported answers keep all of them.
The Solver sees only the unchanged image and question and answers with a
category name, never seeing the boxes, witnesses or $W$
(Appendix~\ref{app:natural-conjunction} gives the grammar and thresholds, and
Figures~\ref{fig:qual-window} and~\ref{fig:two-teachers} in the appendix show abbreviated compiled questions on real images).

The check has a precise scope: with $C(I,q)$ the set of all valid answers,
$W(I,q)\subseteq C(I,q)$ whenever the retained witnesses are sound. A missed target
detection cannot invalidate a positive witness, whereas a missed or incorrect anchor detection can. Therefore, we ask
only positive, existential questions, never questions of absence, uniqueness, or counts. The
detector never sees the question, the Solver's answer, or the supported set, and its inherited supervision comes only from its pretraining on annotated boxes.

\subsection{Solver: supported-set likelihood}
Let $\ell_\theta(a\mid I,q)$ be the log-probability of the complete answer $a$
including its end-of-message token. The Solver maximizes the probability of
the supported event,
\begin{equation}
 \mathcal L_S(I,q)=-s_\theta(I,q),\qquad
 s_\theta(I,q)=\log\sum_{a\in W(I,q)}\exp\ell_\theta(a\mid I,q),
 \label{eq:method-supported-event}
\end{equation}
so any supported answer satisfies the target, and none is chosen arbitrarily.
This is the marginal likelihood of partial-label learning
\citep{feng2020partial}, with a candidate set from executable visual checks
instead of the Solver's own agreement. An erroneous supported answer still
receives credit, and because support is incomplete, lowering $\mathcal L_S$
need not raise the probability of valid answers outside $W$
(Appendix~\ref{app:natural-conjunction}), so we always evaluate the Solver's
raw decoded answers.

In our instantiation only 75 of the 851 teaching questions have more than one supported answer, so the objective reduces to ordinary likelihood for most questions and shows only a minor aggregate effect over learning one supported answer (Section~\ref{sec:ablation}). We keep it for three reasons. First, it is the correct target whenever several answers are supported, since training on one drawn answer lowers the probability of the others. Second, it reduces exactly to ordinary likelihood when only one answer is supported, so it costs nothing. Third, it carries over unchanged to richer grammars and evidence sources, where several supported answers are common.

\subsection{Proposer: paired-progress credit}
The Proposer has its own parameters $\phi$ and scores each candidate question
independently by its YES-minus-NO log-odds under a fixed usefulness prompt that
contains only the image and that question. A softmax over the compiled menu $M$
gives the policy $\pi_\phi(q\mid I,M)$. Each training window draws four teaching images with
their compiled menus, and we sample two batches $B_0,B_1$ of one question per image. Both branches start from
identical Solver, optimizer and random states, take two Solver updates, and are
scored on the same 64 held-out probes $\mathcal P$, one supported question on each of 64 separate photographs:
\begin{equation}
 U_b=\frac1{|\mathcal P|}\sum_{(I,q)\in\mathcal P}
 \big[s_{\theta_b}(I,q)-s_\theta(I,q)\big].
 \label{eq:method-utility}
\end{equation}
With $\Delta=U_0-U_1$ treated as a constant, the Proposer minimizes
\begin{equation}
 \mathcal L_P=-\frac{\Delta}{2}\Big[\sum_{q\in B_0}\log\pi_\phi(q\mid I_q,M_q)
 -\sum_{q\in B_1}\log\pi_\phi(q\mid I_q,M_q)\Big],
 \label{eq:method-paired-credit}
\end{equation}
whose negative gradient is an unbiased estimate of the gradient of expected
two-update probe progress given the current Solver
(Appendix~\ref{app:paired}, where the applied step is clipped AdamW, and Algorithm~\ref{alg:window} gives the full window loop). A
fair coin, not the higher utility, decides which branch the Solver continues
from (the other is discarded), so training follows the sampled policy. Credit therefore depends on
whether a batch improves the Solver on \emph{other} images, not on how much
it confuses the Solver: an invalid or ambiguous question earns nothing unless it
produces progress.

Because the Proposer chooses among two to four verified candidates per image, it cannot earn credit with an invalid question, but the small menu also bounds how far selection can move the curriculum. With menus of five and seven verified candidates per image, the learned Proposer's advantage over a frozen one grows (Appendix~\ref{app:menu}).

Learning-progress teachers are established
\citep{graves2017curriculum,sundaram2026soar}. Our contribution is to measure
progress against evidence-supported targets, so the Solver never trains on
agreement and the Proposer is never paid for disagreement.

\section{Experiments}
\label{sec:experiments}
We report the main results (Section~\ref{sec:main-results}), ablate the Solver target, the Proposer credit and the set
objective (Section~\ref{sec:ablation}), and analyze why evidence targets and progress credit help
(Section~\ref{sec:analysis}).

\subsection{Experimental setup}
\label{sec:setup}
\textbf{Models and arms.} The main backbone is Qwen3.5-9B, while Qwen2.5-VL-7B and Qwen3-VL-8B
\citep{qwen35,qwen25vl2025,qwen3vl2025} (three seeds each), along with InternVL3.5-8B, LLaVA-OneVision-7B, and Gemma3-12B-IT
\citep{internvl35,llavaonevision,gemma3} (one seed each), test generality. Solver and Proposer are separate LoRA roles on
one backbone, trained for 8{,}000 Solver updates on 851 detector-supported questions from 256 photographs, with 64
separate photographs as probes. No benchmark answer enters targets or credit. On Qwen3.5-9B, a frozen-Proposer arm keeps the initial selection policy, starts from identical weights, optimizer, and random states, and trains the Solver in the same way, but never updates the Proposer. It is therefore supervised fine-tuning on detector-derived answers to a fixed question distribution, like SpatialVLM's data \citep{chen2024spatialvlm}, and
our gain over it isolates the contribution of the learned Proposer. Learning the Proposer adds about 10\% wall-clock over this arm (77~s against 70~s per window, Appendix~\ref{app:paired}).

\textbf{Evaluation.} \emph{In-domain} accuracy measures the taught skill: the same grammar compiles 1{,}839 held-out
questions from the 267 of 2{,}048 COCO val2017 images with detector support (teaching and probes use COCO unlabeled2017), and we score the
Solver's raw answers against COCO's human annotations, counting an answer wrong when they cannot resolve it. We report
mean accuracy and its standard deviation over three seeds for our Qwen runs. Raw gains are differences
between the reported mean accuracies. For paired in-domain comparisons, we resolve uncertain answers
conservatively across arms (Appendix~\ref{app:estimand}). Benchmarks use deterministic
parsers, no model judge and, for Qwen3.5-9B, thinking disabled, so its scores sit below the official
thinking-mode results \citep{qwen35}. Of the eleven main benchmarks, MMMU and A-OKVQA were used during development, as was the in-domain evaluation set (Appendix~\ref{app:experimental-details}).

\subsection{Main results}
\label{sec:main-results}
\begin{table*}[t]

\caption{\textbf{Performance comparison with existing self-evolving methods across eleven multimodal benchmarks.} We evaluate three Qwen backbones before and after 8{,}000 Solver updates under our grounded learning curriculum (mean $\pm$ SD over three seeds, Qwen3.5-9B with thinking disabled, highlighted in green). Our curriculum consistently improves all three backbones, raising average accuracy by $+2.88$ on Qwen2.5-VL-7B, $+2.60$ on Qwen3-VL-8B, and $+3.03$ on Qwen3.5-9B. Best directly comparable scores per backbone and benchmark are in bold, and HallB reports question accuracy (aAcc). $\dagger$ denotes published results under original evaluation protocols (not directly comparable), and $\ddagger$ denotes the released MM-Zero round-5 checkpoint evaluated once with our pipeline in a separate run from Qwen3-VL-8B Base. Benchmarks: MMMU \citep{yue2023mmmu}, A-OKVQA \citep{schwenk2022okvqa}, MMStar \citep{chen2024we}, MMBench \citep{liu2024mmbench}, RWQA (RealWorldQA) \citep{realworldqa}, AI2D \citep{kembhavi2016diagram}, ChartQA \citep{masry2022chartqa}, MathVista \citep{lu2024mathvista}, POPE \citep{li2023pope}, HallB (HallusionBench) \citep{guan2024hallusionbench}, and CV-Bench \citep{tong2024cambrian1}.}
\label{tab:main-results}

\centering
\scriptsize

\setlength{\tabcolsep}{1.4pt}
\renewcommand{\arraystretch}{1.07}

\begin{tabularx}{\textwidth}{
    @{}
    >{\centering\arraybackslash}m{2.8em}
    >{\raggedright\arraybackslash}p{4.8em}
    >{\hsize=0.9\hsize\centering\arraybackslash}X  % MMMU
    >{\hsize=1.25\hsize\centering\arraybackslash}X  % A-OKVQA
    >{\hsize=1.0\hsize\centering\arraybackslash}X  % MMStar
    >{\hsize=1.1\hsize\centering\arraybackslash}X  % MMBench
    >{\hsize=0.9\hsize\centering\arraybackslash}X  % RWQA
    >{\hsize=0.85\hsize\centering\arraybackslash}X  % AI2D
    >{\hsize=1.0\hsize\centering\arraybackslash}X  % ChartQA
    >{\hsize=1.1\hsize\centering\arraybackslash}X  % MathVista
    >{\hsize=0.9\hsize\centering\arraybackslash}X  % POPE
    >{\hsize=0.9\hsize\centering\arraybackslash}X  % HallB
    >{\hsize=1.1\hsize\centering\arraybackslash}X  % CV-Bench
    @{}
}

\toprule

& &
\multicolumn{6}{c}{General}
& \multicolumn{1}{c}{Chart}
& \multicolumn{1}{c}{Math}
& \multicolumn{2}{c}{Hallucination}
& \multicolumn{1}{c}{Spatial}
\\

\cmidrule(lr){3-8}
\cmidrule(lr){9-9}
\cmidrule(lr){10-10}
\cmidrule(lr){11-12}
\cmidrule(lr){13-13}

\cellcolor{gray!10!white} Model
& \cellcolor{gray!10!white} Method
& \cellcolor{gray!10!white} MMMU
& \cellcolor{gray!10!white} \mbox{A-OKVQA}
& \cellcolor{gray!10!white} MMStar
& \cellcolor{gray!10!white} MMBench
& \cellcolor{gray!10!white} RWQA
& \cellcolor{gray!10!white} AI2D
& \cellcolor{gray!10!white} ChartQA
& \cellcolor{gray!10!white} MathVista
& \cellcolor{gray!10!white} POPE
& \cellcolor{gray!10!white} HallB
& \cellcolor{gray!10!white} \mbox{CV-Bench}
\\

\midrule

\multirow[c]{4}{=}{%
    \centering
    \rotatebox[origin=c]{90}{%
        \shortstack[c]{%
            \textit{Qwen2.5}\\[-1pt]
            \textit{VL-7B}%
        }%
    }%
}
& Base
& 51.78
& 66.57
& 62.33
& 83.08
& 70.07
& 82.90
& 86.40
& 69.00
& 88.16
& 69.51
& 80.17
\\

& EvoLMM$^\dagger$
& 52.01
& --
& --
& --
& 69.9
& 83.41
& 86.70
& 70.52
& 88.4
& --
& --
\\

& VisPlay$^\dagger$
& 38.27
& --
& --
& --
& 69.67
& --
& --
& --
& --
& 92.32
& --
\\

& \cellcolor{oursrow} Ours
& \cellcolor{oursrow}
  \shortstack{\textbf{54.85}\\[0pt]\scriptsize$\pm$0.92}
& \cellcolor{oursrow}
  \shortstack{\textbf{68.95}\\[0pt]\scriptsize$\pm$0.37}
& \cellcolor{oursrow}
  \shortstack{\textbf{65.38}\\[0pt]\scriptsize$\pm$0.26}
& \cellcolor{oursrow}
  \shortstack{\textbf{87.54}\\[0pt]\scriptsize$\pm$0.47}
& \cellcolor{oursrow}
  \shortstack{\textbf{73.16}\\[0pt]\scriptsize$\pm$0.51}
& \cellcolor{oursrow}
  \shortstack{\textbf{85.40}\\[0pt]\scriptsize$\pm$0.11}
& \cellcolor{oursrow}
  \shortstack{\textbf{86.84}\\[0pt]\scriptsize$\pm$0.65}
& \cellcolor{oursrow}
  \shortstack{\textbf{72.27}\\[0pt]\scriptsize$\pm$0.29}
& \cellcolor{oursrow}
  \shortstack{\textbf{89.57}\\[0pt]\scriptsize$\pm$0.31}
& \cellcolor{oursrow}
  \shortstack{\textbf{72.84}\\[0pt]\scriptsize$\pm$0.15}
& \cellcolor{oursrow}
  \shortstack{\textbf{84.87}\\[0pt]\scriptsize$\pm$0.26}
\\

\midrule

\multirow[c]{5}{=}{%
    \centering
    \rotatebox[origin=c]{90}{%
        \shortstack[c]{%
            \textit{Qwen3}\\[-1pt]
            \textit{VL-8B}%
        }%
    }%
}
& Base
& 60.56
& 65.64
& 65.33
& 85.14
& 70.59
& 83.74
& 84.92
& 60.60
& 88.63
& 71.82
& 86.72
\\

& MM-Zero$^\ddagger$
& 61.22 & 65.61 & 64.93 & 84.97 & 69.67 & 83.74 & 84.24 & 62.30 & 88.32 & 70.98 & 86.63 \\
& CVPD$^\dagger$
& --
& --
& --
& 86.10
& 71.07
& 84.63
& --
& --
& --
& --
& 88.27
\\

& VISE$^\dagger$
& 52.69
& --
& --
& 85.46
& 70.03
& 84.10
& 85.41
& --
& 90.32
& --
& --
\\

& \cellcolor{oursrow} Ours
& \cellcolor{oursrow}
  \shortstack{\textbf{63.81}\\[0pt]\scriptsize$\pm$1.40}
& \cellcolor{oursrow}
  \shortstack{\textbf{67.49}\\[0pt]\scriptsize$\pm$0.46}
& \cellcolor{oursrow}
  \shortstack{\textbf{68.33}\\[0pt]\scriptsize$\pm$0.29}
& \cellcolor{oursrow}
  \shortstack{\textbf{89.29}\\[0pt]\scriptsize$\pm$0.51}
& \cellcolor{oursrow}
  \shortstack{\textbf{72.98}\\[0pt]\scriptsize$\pm$0.28}
& \cellcolor{oursrow}
  \shortstack{\textbf{86.32}\\[0pt]\scriptsize$\pm$0.09}
& \cellcolor{oursrow}
  \shortstack{\textbf{85.24}\\[0pt]\scriptsize$\pm$0.34}
& \cellcolor{oursrow}
  \shortstack{\textbf{62.93}\\[0pt]\scriptsize$\pm$0.32}
& \cellcolor{oursrow}
  \shortstack{\textbf{90.21}\\[0pt]\scriptsize$\pm$0.27}
& \cellcolor{oursrow}
  \shortstack{\textbf{74.52}\\[0pt]\scriptsize$\pm$0.18}
& \cellcolor{oursrow}
  \shortstack{\textbf{91.22}\\[0pt]\scriptsize$\pm$0.33}
\\

\midrule

\multirow[c]{3}{=}{%
    \centering
    \rotatebox[origin=c]{90}{%
        \shortstack[c]{%
            \textit{Qwen3.5}\\[-1pt]
            \textit{9B}%
        }%
    }%
}
& Base
& 64.11
& 64.50
& 70.87
& 83.51
& 75.56
& 85.36
& 86.12
& 53.80
& 89.28
& 72.13
& 86.16
\\

& & & & & & & & & & & & \\[-2pt]

& \cellcolor{oursrow} Ours
& \cellcolor{oursrow}
  \shortstack{\textbf{67.52}\\[0pt]\scriptsize$\pm$1.03}
& \cellcolor{oursrow}
  \shortstack{\textbf{66.69}\\[0pt]\scriptsize$\pm$0.51}
& \cellcolor{oursrow}
  \shortstack{\textbf{74.07}\\[0pt]\scriptsize$\pm$0.25}
& \cellcolor{oursrow}
  \shortstack{\textbf{88.31}\\[0pt]\scriptsize$\pm$0.42}
& \cellcolor{oursrow}
  \shortstack{\textbf{78.47}\\[0pt]\scriptsize$\pm$0.35}
& \cellcolor{oursrow}
  \shortstack{\textbf{88.01}\\[0pt]\scriptsize$\pm$0.08}
& \cellcolor{oursrow}
  \shortstack{\textbf{86.52}\\[0pt]\scriptsize$\pm$0.56}
& \cellcolor{oursrow}
  \shortstack{\textbf{57.93}\\[0pt]\scriptsize$\pm$0.30}
& \cellcolor{oursrow}
  \shortstack{\textbf{90.88}\\[0pt]\scriptsize$\pm$0.21}
& \cellcolor{oursrow}
  \shortstack{\textbf{75.29}\\[0pt]\scriptsize$\pm$0.18}
& \cellcolor{oursrow}
  \shortstack{\textbf{91.01}\\[0pt]\scriptsize$\pm$0.42}
\\

\bottomrule

\end{tabularx}

\end{table*}

\textbf{In-domain.} After 8{,}000 Solver updates, mean accuracy on Qwen3.5-9B rises from
69.82\% to 84.63\%, a raw gain of $+14.81$ percentage points. Most of this gain occurs
in the first 1{,}000 updates (Table~\ref{tab:scaling-summary}).

\textbf{Standard benchmarks.} On Qwen3.5-9B, the eleven-benchmark average increases from 75.58 to 78.61
(Table~\ref{tab:main-results}). The largest gains occur on CV-Bench ($+4.85$) and MMBench ($+4.80$), whose spatial and
object-relation questions resemble the taught ones, whereas ChartQA, which the question grammar never covers, changes by only $+0.40$ points. Part of the MathVista gain reflects fewer truncated answers (Appendix~\ref{app:experimental-details}). With a 2{,}048-token limit or a direct-answer prompt, the gains remain (MathVista $+3.02$ to $+3.07$, MMBench $+3.55$ to $+4.62$, CV-Bench $+4.56$ to $+4.58$), as the short limit accounts for about 1.1 points on MathVista and answer format for about 1.3 on MMBench (Table~\ref{tab:budget}). Figure~\ref{fig:qual-benchmarks-main} illustrates spatial predictions after 5{,}000 updates.

\textbf{Comparison with prior methods.} On Qwen3-VL-8B, the released MM-Zero round-5 checkpoint
averages 74.78 across eleven benchmarks, compared with 74.88 for Base in Table~\ref{tab:main-results}.
We report the $-0.10$-point difference as a descriptive comparison across separate runs.
Our curriculum gains $+2.60$ points. In our evaluation pipeline, retraining EvoLMM for its published 6{,}000 steps \citep{evolmm2025} yields a $+0.80$-point gain, while our re-evaluations of CVPD and VISE change by $-0.04$ to $+0.06$ points. Table~\ref{tab:published-gains} compares our per-benchmark gains with published gains.

\textbf{Other models.} On Qwen2.5-VL-7B, our curriculum improves average accuracy by $+2.88$ points.
In single-seed runs across seven benchmarks on three further model families (Table~\ref{tab:generality}), we evaluate Base and
Ours with the same pipeline as in Table~\ref{tab:main-results}. Every family improves on every
benchmark, with gains of $+1.80$ to $+5.35$ points.
\begin{table}[t]
\caption{\textbf{Generalization of the grounded learning curriculum across additional model families.} We evaluate InternVL3.5-8B \citep{internvl35}, LLaVA-OneVision-7B \citep{llavaonevision}, and Gemma3-12B-IT \citep{gemma3} before and after 8{,}000 Solver updates (single seed, our curriculum highlighted in green). Our method consistently improves every model on every benchmark by $+1.80$ to $+5.35$ points, raising seven-benchmark averages by $+2.97$, $+3.83$, and $+3.76$ points, respectively. Both Base and Ours follow the evaluation protocol of Table~\ref{tab:main-results} (greedy decoding, thinking disabled, deterministic parsers, and Table~\ref{tab:evaluation-protocol} limits), so absolute scores may differ from published technical reports. HallB reports question accuracy (aAcc).}
\label{tab:generality}
\centering
\small
\setlength{\tabcolsep}{2.2pt}
\begin{tabularx}{\linewidth}{l *{8}{>{\centering\arraybackslash}X}}
\toprule
Model & MMMU & MMStar & MMBench & RWQA & AI2D & MathVista & HallB & Avg. \\
\midrule
InternVL3.5-8B & 57.44 & 66.53 & 82.39 & 63.92 & 82.25 & 71.10 & 68.45 & 70.30 \\
\rowcolor{oursrow}
\quad + Ours & \textbf{61.60} & \textbf{69.55} & \textbf{85.59} & \textbf{66.62} & \textbf{84.41} & \textbf{74.85} & \textbf{70.25} & \textbf{73.27} \\
\midrule
LLaVA-OneVision-7B & 47.22 & 57.33 & 80.93 & 64.05 & 78.04 & 53.90 & 60.15 & 63.09 \\
\rowcolor{oursrow}
\quad + Ours & \textbf{51.21} & \textbf{61.01} & \textbf{86.28} & \textbf{67.37} & \textbf{81.72} & \textbf{58.41} & \textbf{62.41} & \textbf{66.92} \\
\midrule
Gemma3-12B-IT & 51.33 & 53.20 & 76.20 & 51.50 & 77.98 & 42.50 & 59.41 & 58.87 \\
\rowcolor{oursrow}
\quad + Ours & \textbf{55.69} & \textbf{56.50} & \textbf{79.88} & \textbf{55.22} & \textbf{81.77} & \textbf{47.61} & \textbf{61.76} & \textbf{62.63} \\
\bottomrule
\end{tabularx}
\end{table}

\subsection{Ablation study}
\label{sec:ablation}
\begin{figure}[t]
\centering
\begin{minipage}[b]{0.325\linewidth}
  \centering
  \includegraphics[width=\linewidth]{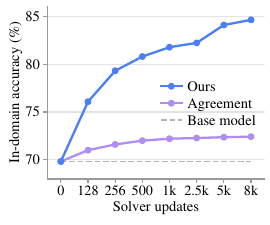}\\[-2pt]
  {\small (a) Solver target}
\end{minipage}\hfill
\begin{minipage}[b]{0.325\linewidth}
  \centering
  \includegraphics[width=\linewidth]{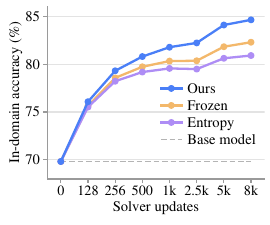}\\[-2pt]
  {\small (b) Proposer credit}
\end{minipage}\hfill
\begin{minipage}[b]{0.325\linewidth}
  \centering
  \includegraphics[width=\linewidth]{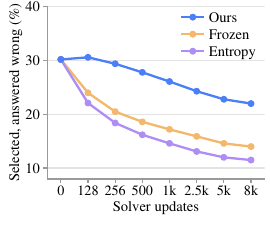}\\[-2pt]
  {\small (c) What the Proposer selects}
\end{minipage}
    \vspace{-0.7em}
\caption{\textbf{Training dynamics and question selection across curriculum components on Qwen3.5-9B.} Panels (a) and (b) show mean in-domain accuracy over three seeds across 8{,}000 Solver updates. \textbf{(a)~Solver target:} Detector-supported evidence targets steadily improve accuracy (69.82\% to 84.63\%), whereas majority-vote agreement targets stall near 72.41\% under the same learned Proposer. \textbf{(b)~Proposer credit:} With evidence targets fixed, paired-progress credit consistently outperforms both a frozen Proposer and an entropy-credited Proposer (as in EvoLMM). \textbf{(c)~Proposer selection:} Share of selected questions answered outside the supported set by the current Solver (higher indicates more unsolved items), showing that progress credit keeps targeting unmastered questions.}
\label{fig:fork}
\label{fig:proposer-curve}
\end{figure}

\begin{table}[t]
\caption{\textbf{Ablation of Solver supervision targets and Proposer credit assignment on Qwen3.5-9B.} All configurations initialize from the same base checkpoint and run for 8{,}000 Solver updates (mean over three seeds, full curriculum highlighted in green). Detector-supported evidence targets drive the largest gain, raising accuracy from 69.82\% to 82.29\% in-domain and 75.58\% to 77.31\% on the eleven-benchmark average even with a frozen Proposer, while paired-progress credit adds a further consistent improvement over frozen, uniform, and entropy-credited Proposers. In-domain denotes accuracy on 1{,}839 held-out questions (Section~\ref{sec:setup}), and Avg.\ denotes the eleven-benchmark mean (Table~\ref{tab:main-results}). Per-window cost (four AMD MI250X GCDs per run on LUMI) is 77~s for progress credit, 70~s for a frozen Proposer, and 38~s for single-branch fine-tuning.}
\label{tab:ablation-effects}
\centering
\small
\setlength{\tabcolsep}{3.4pt}
\begin{tabular}{llcccccc}
\toprule
Solver target & Proposer credit & In-domain & Avg. & CV-Bench & MMBench & MathVista & POPE \\
\midrule
Base model & --- & 69.82 & 75.58 & 86.16 & 83.51 & 53.80 & 89.28 \\
\midrule
Agreement & Entropy (EvoLMM) & 72.00 & 75.99 & 87.47 & 85.09 & 56.07 & 88.66 \\
Agreement & Progress & 72.41 & 76.18 & 87.78 & 85.34 & 55.90 & 88.87 \\
Evidence & Frozen & 82.29 & 77.31 & 88.81 & 86.31 & 56.83 & 89.86 \\
Evidence & Uniform & 82.16 & 77.19 & 88.64 & 86.18 & 56.73 & 89.79 \\
Evidence & Entropy & 80.90 & 77.21 & 88.58 & 86.36 & 56.67 & 89.74 \\
\rowcolor{oursrow}
Evidence & Progress (ours) & $\mathbf{84.63}$ & $\mathbf{78.61}$ & $\mathbf{91.01}$ & $\mathbf{88.31}$ & $\mathbf{57.93}$ & $\mathbf{90.88}$ \\
\bottomrule
\end{tabular}
\end{table}

Our curriculum modifies two coupled signals of standard self-evolving loops: \emph{what to trust} (detector-supported answer sets instead of majority votes) and \emph{what to learn} (paired-progress credit instead of uncertainty rewards). Table~\ref{tab:ablation-effects} crosses Solver supervision against Proposer credit under identical initialization and budgets (8{,}000 updates on Qwen3.5-9B, three seeds), while Figure~\ref{fig:fork} tracks each arm across training.

\textbf{Solver target (what to trust).} Grounding Solver targets drives most of the gain. With the learned Proposer fixed, majority-vote targets (five base draws, falling outside $W$ on 228 of 851 teaching questions, 26.8\%, Appendix~\ref{app:dynamics}) stall at 72.00\% after 500 updates and reach 72.41\% after 8{,}000 (Figure~\ref{fig:fork}a, Table~\ref{tab:scaling-summary}). Evidence targets raise in-domain accuracy to 84.63\% ($+12.22$ raw) and lift the eleven-benchmark mean by $+2.43$ points (76.18\% $\to$ 78.61\%, Table~\ref{tab:ablation-effects}). Continuing from the same 256-update checkpoints with a frozen Proposer confirms this target effect in every seed ($+7.79\pm1.26$ paired in-domain at 500 updates and $+10.31\pm1.18$ at 8{,}000, Table~\ref{tab:component-comparisons}). Even with a frozen Proposer, evidence targets recover 12.47 of the 14.81-point raw in-domain gain (69.82\% $\to$ 82.29\%) and 1.73 of the 3.03-point benchmark gain (75.58\% $\to$ 77.31\%).

\textbf{Proposer credit (what to learn).} With evidence targets fixed, learning which verified questions to teach adds a smaller, consistent gain when rewarded for measured Solver progress. Over a frozen Proposer, paired-progress credit adds $+2.30\pm0.90$ paired points in-domain (82.29\% $\to$ 84.63\% raw, 95\% $t$-interval $[0.06,4.54]$) and $+1.30\pm0.20$ on benchmarks (77.31\% $\to$ 78.61\%, 95\% $t$-interval $[0.80,1.80]$) at 8{,}000 updates, widening from $+0.40$ at 128 updates (Figure~\ref{fig:fork}b, Table~\ref{tab:scaling-summary}). Uniform selection over the same menus matches frozen selection (82.16\% in-domain, 77.19\% benchmarks), whereas entropy credit (as in EvoLMM) stays \emph{below} frozen at every checkpoint (80.90\% vs.\ 82.29\% in-domain and $1.40$ points behind ours on benchmarks), and six alternative development designs likewise failed to beat frozen or uniform selection (Appendix~\ref{app:historical}).

\textbf{Compute and menu-size controls.} First, doubling single-branch frozen-Proposer fine-tuning to 16{,}000 updates to match wall-clock time (84.4~h vs.\ 85.6~h) yields only 82.67\% in-domain and 77.37\% on benchmarks, leaving our loop ahead by $+1.92\pm0.38$ paired in-domain and $+1.24\pm0.12$ benchmark points (Appendix~\ref{app:compute}, Table~\ref{tab:compute}). Second, expanding menus from $K=3$ to $K=5$ and $K=7$ verified candidates widens the paired margin over frozen ($+2.21 \to +2.86 \to +3.44$, Appendix~\ref{app:menu}, Table~\ref{tab:menu}), showing that our main 2-to-4-candidate menus bound rather than inflate the curriculum benefit.

\textbf{Set objective.} Replacing the full supported-set marginal likelihood with a single uniformly sampled supported answer changes in-domain accuracy by only $+0.08\pm0.84$ points after 8{,}000 updates ($+0.00\pm0.90$ after 500 updates, Appendix~\ref{app:dynamics}, Table~\ref{tab:component-comparisons}). This minor aggregate difference is expected because only 75 of the 851 teaching questions (8.8\%) have more than one supported answer under our spatial grammar. Keeping the set objective costs nothing on single-answer items while avoiding arbitrary penalization of valid alternative answers whenever several witnesses exist.

\subsection{Analysis}
\label{sec:analysis}
\definecolor{qualgood}{HTML}{1F9D68}\definecolor{qualbad}{HTML}{D9483E}
\providecommand{\qualok}{\tikz[x=1em,y=1em,baseline=-0.1em]\draw[qualgood,line width=0.8pt,line cap=round,line join=round](0,0.35)--(0.25,0.08)--(0.7,0.62);}
\providecommand{\qualbad}{\tikz[x=1em,y=1em,baseline=-0.1em]\draw[qualbad,line width=0.8pt,line cap=round](0.05,0.05)--(0.6,0.6)(0.05,0.6)--(0.6,0.05);}
\providecommand{\qualcell}[4]{\begin{minipage}[t]{0.242\linewidth}\scriptsize\raggedright
  #1
  \includegraphics[width=\linewidth]{#2}\par\vspace{1pt}
  \parbox[t][2\baselineskip][t]{\linewidth}{\raggedright #3}\par #4\end{minipage}}
\begin{figure}[t]
\centering
\qualcell{}{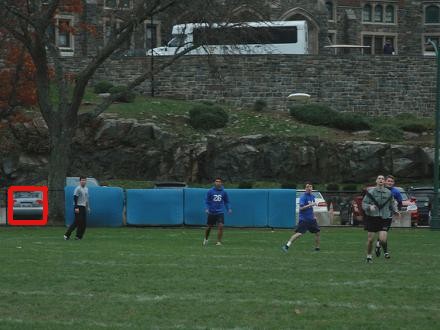}{(a)~Where is the car (red) relative to the truck?}{\textcolor{qualbad}{above}\,\qualbad{} $\rightarrow$ \textcolor{qualgood}{below}\,\qualok{}}\hfill\qualcell{}{}{(b)~Where is the dining table relative to the couch?}{\textcolor{qualbad}{above}\,\qualbad{} $\rightarrow$ \textcolor{qualgood}{below}\,\qualok{}}\hfill\qualcell{}{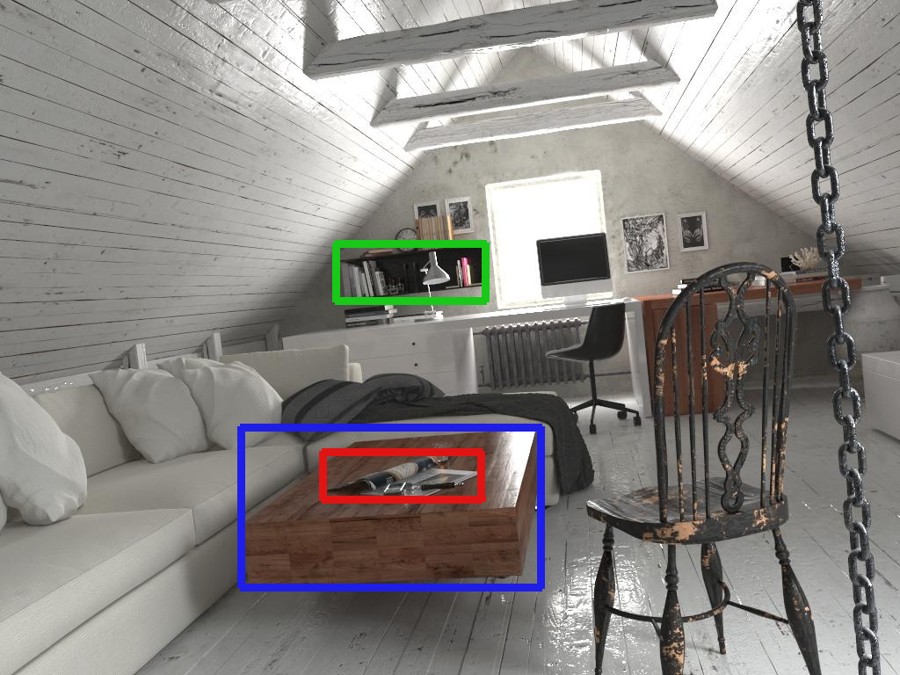}{(c)~Closer to the books (red): table (blue) or bookcase (green)?}{\textcolor{qualbad}{bookcase}\,\qualbad{} $\rightarrow$ \textcolor{qualgood}{table}\,\qualok{}}\hfill\qualcell{}{}{(d)~Closer to the camera: chair (red) or bookcase (blue)?}{\textcolor{qualbad}{bookcase}\,\qualbad{} $\rightarrow$ \textcolor{qualgood}{chair}\,\qualok{}}%
\vspace{-2pt}
\caption{\textbf{Qualitative comparison of base and grounded-curriculum predictions on spatial benchmarks.} Each example compares the base Qwen3.5-9B prediction (\textcolor{qualbad}{red}) against the trained Solver after 5{,}000 updates (\textcolor{qualgood}{green}, agreed across six runs covering three seeds each with frozen and learned Proposers). Grounding on 2D object relations directly improves relative positioning in (a) and (b) and transfers qualitatively to distance (c) and depth (d) reasoning. Boxes are thickened for visibility, and additional benchmark examples appear in Figure~\ref{fig:qual-benchmarks}.}
\label{fig:qual-benchmarks-main}
\end{figure}

\textbf{Why evidence targets help (breaking Solver bias).} Agreement training fails when all five base-model draws agree on the same wrong label, certifying that mistake as ground truth (Section~\ref{sec:solver}). Across the 69 held-out questions with unanimous base errors at 500 updates (Figure~\ref{fig:two-teachers}, Appendix~\ref{app:composition-transfer}), the detector supports a different answer on 44 items. There, agreement training repeats the wrong label in every prediction, whereas evidence training corrects 36\% of them (47 of 132 answers across three seeds). On the remaining 25 items where the detector shares the Solver's error (e.g., mistaking a tennis-ball basket for a chair in Figure~\ref{fig:two-teachers}g), nearly all predictions remain wrong (96\% for evidence, 100\% for agreement). External grounding does not need to be error-free: although 10.9\% of detector-supported claims (239 of 2{,}191, affecting 220 of 1{,}839 sets) are false under COCO annotations, detector errors are largely decoupled from the Solver's unanimous mistakes, lifting a frozen-Proposer Solver from 69.82\% to 79.72\% within 500 updates (Table~\ref{tab:scaling-summary}).

\textbf{What the Proposer selects (avoiding Proposer bias).} Figure~\ref{fig:fork}c tracks the share of selected questions the Solver currently misses ($a \notin W$). Under frozen and entropy-credited Proposers this share drops quickly, whereas progress credit stays focused on unsolved items throughout (23.74\% vs.\ 15.31\% frozen across 4{,}000 windows). Structural analysis (Appendix~\ref{app:choices}, Table~\ref{tab:choices}) shows that while the frozen Proposer mirrors the raw menus, the learned Proposer keeps directions balanced (``left/right'', ``above/below'') and shifts toward harder \emph{two-anchor} questions (45.81\% vs.\ 39.37\% frozen and 38.90\% in menus) and \emph{rarer anchors} (top-4 categories drop from 54.92\% to 47.29\%), while slightly avoiding multi-answer ambiguity (7.64\% with $|W|>1$ vs.\ 9.06\% frozen). Entropy credit falls below frozen selection in Figure~\ref{fig:fork}c because dispersed Solver answers on verified menus often reflect multi-answer items rather than high teaching value (Section~\ref{sec:proposer}). Evaluating 8{,}000-update checkpoints on 758 \emph{fresh probes} from 107 unseen images confirms that most of the advantage transfers beyond the 64 reward probes ($+2.07\pm0.65$ vs.\ $+3.65\pm0.90$ percentage points of detector-supported accuracy over frozen, Appendix~\ref{app:fresh}, Table~\ref{tab:fresh}), with the narrower gap indicating mild probe overfitting (Section~\ref{sec:limitations}).

\textbf{Skill transfer and compositionality.} External gains concentrate on detector-verifiable spatial and relational tasks such as CV-Bench ($+4.85$, with 28 unanimously corrected vs.\ 15 lost items across six 5{,}000-update runs, Appendix~\ref{app:examples}) and MMBench ($+4.80$), while out-of-grammar ChartQA barely moves ($+0.40$). Qualitative examples in Figure~\ref{fig:qual-benchmarks-main} (and Figure~\ref{fig:qual-benchmarks}) show that 2D object-relation grounding transfers to relative positioning and qualitative depth/distance comparisons on unseen scenes. The Solver also generalizes compositionally: on 756 held-out in-domain questions with unseen relation-anchor compositions, our curriculum gains $+12.92\pm0.61$ points over base ($+12.35\pm0.72$ frozen, paired Proposer effect $+0.49\pm0.63$, Appendix~\ref{app:composition-transfer}), confirming that transfer is driven primarily by evidence-grounded targets across all six tested backbones.

\section{Limitations and Discussion}
\label{sec:limitations}
The evidence inherits the detector's annotated pretraining and is fallible and incomplete, and the grammar covers only
existential spatial conjunctions over object categories, which limits gains to the skills it teaches. COCO validation
was used in developing the detector, and our development cohorts are not fresh confirmation data. The bias studies
measure unanimous errors, executable invalidity and local update effects, not long-run harm. Most of the gain comes
from the evidence targets, which detector-supervised fine-tuning with a frozen Proposer already obtains, whereas the learned
Proposer adds less ($+1.30$ on the benchmark average). It selects among only two to four compiled candidates per image, its effect on unseen compositions is not distinguishable from zero (Appendix~\ref{app:composition-transfer}), and its credit is measured on a fixed set of 64 probes, which it could overfit. On fresh probes that were never used to reward the Proposer, its advantage shrinks but remains (Appendix~\ref{app:fresh}), and rotating probe sets during training is a natural extension. Richer grammars would also give larger menus, leaving the learned Proposer more room to choose, as our menu-size experiment suggests (Appendix~\ref{app:menu}). Three-seed standard deviations are rough, and we do not compare
against a matched self-judging baseline.

\textbf{Beyond object detection.} The curriculum needs only a component outside the Solver that can tell which answers
the image supports. The detector witnesses spatial relations, which is why chart reading barely moves.
Other skills call for OCR, a chart parser, a depth estimator for 3D relations \citep{chen2024spatialvlm}, a segmenter for
counting and absent objects (which POPE tests but our positive-only grammar cannot ask about), or a program executor
for geometry \citep{zhao2025absolutezero}. Several could run side by side, with the paired-progress Proposer learning
which teaches most, while the error rate of each must be measured just as for the detector.
We plan to test these extensions as future work.

\section{Conclusion}
Self-evolving multimodal models take both training labels and question rewards from their own answers, and both signals
fail: unanimous errors, which no vote count can flag, make up 14.5\% to 76.7\% of wrong majority answers, and entropy
rewards favor invalid questions. Our curriculum separates the two decisions, teaching the answers that detector
evidence supports and crediting questions by the progress they produce. On Qwen3.5-9B, evidence targets give most of
the gain, raising in-domain accuracy by 12.22 percentage points over agreement in raw scores. Compared with a frozen Proposer, progress
credit yields paired gains of $+2.30$ points in-domain and $+1.30$ points across eleven benchmarks. Self-evolution needs a correctness signal from outside the model's answers,
and the component that supplies it decides which skills the model can teach itself.

\subsection*{Ethics statement}
This work uses only public data: COCO images \citep{lin2014coco} for teaching, probes and in-domain evaluation, and the
public evaluation splits of the benchmarks in Table~\ref{tab:main-results}, under their original terms. It involves
no human subjects, no crowdsourcing and no new data collection, and we release no images. COCO photographs show
people, so the detector-derived questions ask only about object categories and their positions, never about
identities or personal attributes. The supervision inherits the detector's pretraining on annotated boxes, including
its category coverage and its errors (10.9\% of supported claims are false, Appendix~\ref{app:composition-transfer}),
so a model trained this way can learn those errors. Benchmark answers never enter training targets or rewards, and
development benchmarks that were exposed during method design are marked as such (Appendix~\ref{app:experimental-details}).
Our findings concern how self-training loops can reinforce their own mistakes, and we see no direct path to harmful use
beyond that of the underlying models.

\subsection*{Reproducibility statement}
Section~\ref{sec:method} and Appendix~\ref{app:natural-conjunction} specify the question grammar, detector settings,
both losses, the paired-progress credit, adapter and optimizer settings, the training schedule and the conservative
estimand. Appendix~\ref{app:experimental-details} lists every evaluation population, metric, parser and answer limit,
and states which populations were used during development. Appendices~\ref{app:prevalence} and~\ref{app:proposer}
give the protocols and full counts behind the two biases, and Appendices~\ref{app:mechanism-tables} and~\ref{app:proposer-analyses} give the full
results behind Section~\ref{sec:experiments}, including the Proposer designs that failed.

\subsection*{AI use statement}
In this work, we used AI tools, including Claude (Anthropic) as a coding agent, to help with coding and implementing the method, give
feedback on the design of experiments, and help analyze and interpret results. We have strictly not used AI tools
to generate datasets, formulate mathematical claims or write proofs, and translation, dataset cleaning and qualitative
data analysis are not applicable to this work. We additionally used AI tools for literature search, code
editing, and polishing the text. The authors designed the study, reviewed all AI-assisted work, checked
every experiment, reported number and citation, and take full responsibility for the content of this paper, including
text, claims and artifacts produced with generative AI.

\section*{Acknowledgements}
The computations were enabled by LUMI hosted by CSC (Finland) and LUMI consortium, and by Berzelius resource provided by the Knut and Alice Wallenberg Foundation at the NSC.

\setlength{\bibsep}{3pt plus 0.5pt minus 0.5pt}
\bibliographystyle{plainnat}
\bibliography{main}

@inproceedings{jiang2022pseudoq,
  title={{Pseudo-Q}: Generating Pseudo Language Queries for Visual Grounding},
  author={Jiang, Haojun and Lin, Yuanze and Han, Dongchen and Song, Shiji and Huang, Gao},
  booktitle={2022 IEEE/CVF Conference on Computer Vision and Pattern Recognition (CVPR)},
  pages={15492--15502},
  year={2022},
  organization={IEEE},
  doi={10.1109/CVPR52688.2022.01507}
}

@article{heng2026eve,
  title={{EVE}: Verifiable self-evolution of {MLLMs} via executable visual transformations},
  author={Heng, Yongrui and Jiang, Chaoya and Yang, Han and Zhang, Shikun and Ye, Wei},
  journal={arXiv preprint arXiv:2604.18320},
  year={2026}
}

@article{he2026ttiq,
  title={Harnessing Image Question Dependence for Better {VLM} Test-time Reinforcement Learning},
  author={He, Xinrui and Li, Ting-Wei and Wang, Junting and Ai, Mengting and He, Xinyu and Tong, Hanghang and He, Jingrui},
  journal={arXiv preprint arXiv:2609.13296},
  year={2026}
}

@inproceedings{lin2014coco,
  title = {Microsoft {COCO}: Common Objects in Context},
  author = {Lin, Tsung-Yi and Maire, Michael and Belongie, Serge and Hays, James and Perona, Pietro and Ramanan, Deva and Doll{\'a}r, Piotr and Zitnick, C. Lawrence},
  booktitle = {European Conference on Computer Vision (ECCV)},
  pages = {740--755},
  year = {2014}
}

@inproceedings{cheng2024spatialrgpt,
  title = {{SpatialRGPT}: Grounded Spatial Reasoning in Vision-Language Models},
  author = {Cheng, An-Chieh and Yin, Hongxu and Fu, Yang and Guo, Qiushan and Yang, Ruihan and Kautz, Jan and Wang, Xiaolong and Liu, Sifei},
  booktitle = {Advances in Neural Information Processing Systems},
  year = {2024},
  url = {https://arxiv.org/abs/2406.01584}
}

@inproceedings{xia2024less,
  title = {{LESS}: Selecting Influential Data for Targeted Instruction Tuning},
  author = {Xia, Mengzhou and Malladi, Sadhika and Gururangan, Suchin and Arora, Sanjeev and Chen, Danqi},
  booktitle = {International Conference on Machine Learning},
  year = {2024},
  url = {https://arxiv.org/abs/2402.04333}
}

@inproceedings{wang2026visionzero,
  title = {{Vision-Zero}: Scalable {VLM} Self-Evolution via Multi-Agent Self-Play},
  author = {Wang, Qinsi and Liu, Bo and Zhou, Tianyi and Shi, Jing and Lin, Yueqian and Chen, Yiran and Li, Hai Helen and Wan, Kun and Zhao, Wentian},
  booktitle = {International Conference on Learning Representations},
  year = {2026},
  url = {https://arxiv.org/abs/2509.25541}
}

@article{evolmm2025,
  title = {{EvoLMM}: Self-Evolving Large Multimodal Models with Continuous Rewards},
  author = {Thawakar, Omkar and Venkatraman, Shravan and Thawkar, Ritesh and Shaker, Abdelrahman and Cholakkal, Hisham and Anwer, Rao Muhammad and Khan, Salman and Khan, Fahad},
  journal = {arXiv preprint arXiv:2511.16672},
  year = {2025},
  note = {Version 4, revised June 9, 2026},
  url = {https://arxiv.org/abs/2511.16672v4}
}

@inproceedings{li2023pope,
  title = {Evaluating Object Hallucination in Large Vision-Language Models},
  author = {Li, Yifan and Du, Yifan and Zhou, Kun and Wang, Jinpeng and Zhao, Xin and Wen, Ji-Rong},
  booktitle = {Proceedings of the 2023 Conference on Empirical Methods in Natural Language Processing},
  year = {2023},
  pages = {292--305},
  publisher = {Association for Computational Linguistics},
  doi = {10.18653/v1/2023.emnlp-main.20},
  url = {https://aclanthology.org/2023.emnlp-main.20/}
}

@article{qwen25vl2025,
  title = {{Qwen2.5-VL} Technical Report},
  author = {Bai, Shuai and Chen, Keqin and Liu, Xuejing and Wang, Jialin and Ge, Wenbin and Song, Sibo and others},
  journal = {arXiv preprint arXiv:2502.13923},
  year = {2025},
  url = {https://arxiv.org/abs/2502.13923}
}

@article{qwen3vl2025,
  title = {{Qwen3-VL} Technical Report},
  author = {Bai, Shuai and Cai, Yuxuan and Chen, Ruizhe and Chen, Keqin and Chen, Xionghui and Cheng, Zesen and others},
  journal = {arXiv preprint arXiv:2511.21631},
  year = {2025},
  url = {https://arxiv.org/abs/2511.21631}
}

@misc{qwen35,
  title = {{Qwen3.5}: Towards Native Multimodal Agents},
  author = {{Qwen Team}},
  month = feb,
  year = {2026},
  url = {https://qwen.ai/blog?id=qwen3.5}
}

@article{deepseekmath2024,
  title = {{DeepSeekMath}: Pushing the Limits of Mathematical Reasoning in Open Language Models},
  author = {Shao, Zhihong and Wang, Peiyi and Zhu, Qihao and Xu, Runxin and Song, Junxiao and Bi, Xiao and Zhang, Haowei and Zhang, Mingchuan and Li, Y. K. and Wu, Y. and Guo, Daya},
  journal = {arXiv preprint arXiv:2402.03300},
  year = {2024},
  url = {https://arxiv.org/abs/2402.03300}
}

@article{internvl35,
  title = {{InternVL3.5}: Advancing Open-Source Multimodal Models in Versatility, Reasoning, and Efficiency},
  author = {Wang, Weiyun and Gao, Zhangwei and Gu, Lixin and Pu, Hengjun and Cui, Long and Wei, Xingguang and Liu, Zhaoyang and Jing, Linglin and Ye, Shenglong and Shao, Jie and others},
  journal = {arXiv preprint arXiv:2508.18265},
  year = {2025},
  url = {https://arxiv.org/abs/2508.18265}
}

@article{llavaonevision,
  title = {{LLaVA-OneVision}: Easy Visual Task Transfer},
  author = {Li, Bo and Zhang, Yuanhan and Guo, Dong and Zhang, Renrui and Li, Feng and Zhang, Hao and Zhang, Kaichen and Zhang, Peiyuan and Li, Yanwei and Liu, Ziwei and Li, Chunyuan},
  journal = {arXiv preprint arXiv:2408.03326},
  year = {2024},
  url = {https://arxiv.org/abs/2408.03326}
}

@article{he2025visplay,
  title = {{VisPlay: Self-Evolving Vision-Language Models from Images}},
  author = {He, Yicheng and Huang, Chengsong and Li, Zongxia and Huang, Jiaxin and Yang, Yonghui},
  journal = {arXiv preprint arXiv:2511.15661},
  year = {2025},
  note = {Version 2},
  url = {https://arxiv.org/abs/2511.15661v2}
}

@article{xu2026rise,
  title = {{RISE: Reliable Improvement in Self-Evolving Vision-Language Models}},
  author = {Xu, Chaoran and Miao, Yingmao and Zhang, Pengfei and Dou, Hao and Sun, Lei and Chu, Xiangxiang},
  journal = {arXiv preprint arXiv:2605.20914},
  year = {2026},
  note = {Version 2},
  url = {https://arxiv.org/abs/2605.20914v2}
}

@article{liang2026questioner,
  title = {{Self-Evolving Visual Questioner}},
  author = {Liang, Yijun and Zhou, Hengguang and Li, Ming and Li, Lichen and Hsieh, Cho-Jui and Zhou, Tianyi},
  journal = {arXiv preprint arXiv:2606.13929},
  year = {2026},
  note = {Version 1},
  url = {https://arxiv.org/abs/2606.13929v1}
}

@inproceedings{chen2024spatialvlm,
  title = {{SpatialVLM: Endowing Vision-Language Models with Spatial Reasoning Capabilities}},
  author = {Chen, Boyuan and Xu, Zhuo and Kirmani, Sean and Ichter, Brian and Sadigh, Dorsa and Guibas, Leonidas and Xia, Fei},
  booktitle = {Proceedings of the IEEE/CVF Conference on Computer Vision and Pattern Recognition},
  pages = {14455--14465},
  year = {2024},
  url = {https://openaccess.thecvf.com/content/CVPR2024/html/Chen_SpatialVLM_Endowing_Vision-Language_Models_with_Spatial_Reasoning_Capabilities_CVPR_2024_paper.html}
}

@article{li2026spatialevo,
  title = {{SpatialEvo: Self-Evolving Spatial Intelligence via Deterministic Geometric Environments}},
  author = {Li, Dingming and Zhao, Yingxiu and Cheng, Xinrui and Lin, Kangheng and Peng, Hongbo and Li, Hongxing and Wang, Zixuan and Dai, Yuhong and Li, Haodong and Wang, Jia and Shi, Yukang and Zhao, Liang and Sun, Jianjian and Ge, Zheng and Zhang, Xiangyu and Lu, Weiming and Xiao, Jun and Zhuang, Yueting and Shen, Yongliang},
  journal = {arXiv preprint arXiv:2604.14144},
  year = {2026},
  note = {Version 1},
  url = {https://arxiv.org/abs/2604.14144v1}
}

@article{he2026activezero,
  title = {{Active Zero: Self-Evolving Vision-Language Models through Active Environment Exploration}},
  author = {He, Jinghan and Fang, Junfeng and Xiong, Feng and Yao, Zijun and Shen, Fei and Guo, Haiyun and Wang, Jinqiao and Chua, Tat-Seng},
  journal = {arXiv preprint arXiv:2602.11241},
  year = {2026},
  note = {Version 1},
  url = {https://arxiv.org/abs/2602.11241v1}
}

@article{wu2026judge,
  title = {{When Models Judge Themselves: Unsupervised Self-Evolution for Multimodal Reasoning}},
  author = {Wu, Zhengxian and Shi, Kai and Zhang, Chuanrui and Liao, Zirui and Yang, Jun and Yang, Ni and Peng, Qiuying and Zhang, Luyuan and Xu, Hangrui and Su, Tianhuang and Yang, Zhenyu and Lu, Haonan and Wang, Haoqian},
  journal = {arXiv preprint arXiv:2603.21289},
  year = {2026},
  note = {Version 2},
  url = {https://arxiv.org/abs/2603.21289v2}
}

@article{chu2026jzero,
  title = {{J-Zero: Unified Challenger--Solver--Judge Co-Evolution from Zero Data}},
  author = {Chu, Gyouk and Jeon, Myeongho and Yang, Eunho},
  journal = {arXiv preprint arXiv:2608.26582},
  year = {2026},
  note = {Version 1},
  url = {https://arxiv.org/abs/2608.26582v1}
}

@article{venkatraman2026vise,
  title = {{Paying More Attention to Visual Tokens in Self-Evolving Large Multimodal Models}},
  author = {Venkatraman, Shravan and Thawkar, Ritesh and Thawakar, Omkar and Anwer, Rao Muhammad and Cholakkal, Hisham and Khan, Salman and Khan, Fahad},
  journal = {arXiv preprint arXiv:2606.27373},
  year = {2026},
  note = {Version 1},
  url = {https://arxiv.org/abs/2606.27373v1}
}

@article{venkatraman2026cvpd,
  title = {{Perception Before Supervision: Self-Contained Visual Distillation from Counterfactual Blind Spots}},
  author = {Venkatraman, Shravan and Thawakar, Omkar and Thawkar, Ritesh and Shaker, Abdelrahman and Anwer, Rao Muhammad},
  journal = {arXiv preprint arXiv:2608.09931},
  year = {2026},
  note = {Version 1},
  url = {https://arxiv.org/abs/2608.09931v1}
}

@article{li2026s2vopd,
  title = {{Self-Supervised Visual On-Policy Distillation}},
  author = {Li, Yijiang and Liang, Yijun and Tian, Yunjie and Wang, Bingyang and Zhang, Ke and Yin, Zhenfei and Fu, Di and Torr, Philip and Vasconcelos, Nuno},
  journal = {arXiv preprint arXiv:2608.14144},
  year = {2026},
  note = {Version 1},
  url = {https://arxiv.org/abs/2608.14144v1}
}

@article{zhao2025absolutezero,
  title = {{Absolute Zero: Reinforced Self-play Reasoning with Zero Data}},
  author = {Zhao, Andrew and Wu, Yiran and Yue, Yang and Wu, Tong and Xu, Quentin and Yue, Yang and Lin, Matthieu and Wang, Shenzhi and Wu, Qingyun and Zheng, Zilong and Huang, Gao},
  journal = {arXiv preprint arXiv:2505.03335},
  year = {2025},
  note = {Version 3},
  url = {https://arxiv.org/abs/2505.03335v3}
}

@article{li2026mmzero,
  title = {{MM-Zero: Self-Evolving Multi-Model Vision Language Models From Zero Data}},
  author = {Li, Zongxia and Du, Hongyang and Huang, Chengsong and Wu, Xiyang and Yu, Lantao and He, Yicheng and Xie, Jing and Wu, Xiaomin and Liu, Zhichao and Zhang, Jiarui and Liu, Fuxiao},
  journal = {arXiv preprint arXiv:2603.09206},
  year = {2026},
  note = {Version 1},
  url = {https://arxiv.org/abs/2603.09206v1}
}

@article{sundaram2026soar,
  title = {{Teaching Models to Teach Themselves: Reasoning at the Edge of Learnability}},
  author = {Sundaram, Shobhita and Quan, John and Kwiatkowski, Ariel and Ahuja, Kartik and Ollivier, Yann and Kempe, Julia},
  journal = {arXiv preprint arXiv:2601.18778},
  year = {2026},
  note = {Version 3},
  url = {https://arxiv.org/abs/2601.18778v3}
}

@article{chen2026infuser,
  title = {{INFUSER}: Influence-Guided Self-Evolution Improves Reasoning},
  author = {Chen, Siyu and Lu, Miao and Wu, Beining and Sheen, Heejune and Zhang, Fengzhuo and Li, Shuangning and Li, Zhiyuan and Blanchet, Jose and Wang, Tianhao and Yang, Zhuoran},
  journal = {arXiv preprint arXiv:2606.09052},
  year = {2026},
  note = {Version 4},
  url = {https://arxiv.org/abs/2606.09052v4}
}

@article{zweiger2025seal,
  title = {Self-Adapting Language Models},
  author = {Zweiger, Adam and Pari, Jyothish and Guo, Han and Aky{\"u}rek, Ekin and Kim, Yoon and Agrawal, Pulkit},
  journal = {arXiv preprint arXiv:2506.10943},
  year = {2025},
  note = {Version 2},
  url = {https://arxiv.org/abs/2506.10943v2}
}

@inproceedings{graves2017curriculum,
  title = {Automated Curriculum Learning for Neural Networks},
  author = {Graves, Alex and Bellemare, Marc G. and Menick, Jacob and Munos, R{\'e}mi and Kavukcuoglu, Koray},
  booktitle = {Proceedings of the 34th International Conference on Machine Learning},
  series = {Proceedings of Machine Learning Research},
  volume = {70},
  pages = {1311--1320},
  publisher = {PMLR},
  year = {2017},
  url = {https://proceedings.mlr.press/v70/graves17a.html}
}

@article{huang2025rzero,
  title = {{R-Zero: Self-Evolving Reasoning LLM from Zero Data}},
  author = {Huang, Chengsong and Yu, Wenhao and Wang, Xiaoyang and Zhang, Hongming and Li, Zongxia and Li, Ruosen and Huang, Jiaxin and Mi, Haitao and Yu, Dong},
  journal = {arXiv preprint arXiv:2508.05004},
  year = {2025},
  note = {Version 4},
  url = {https://arxiv.org/abs/2508.05004v4}
}

@article{sunil2026ireasoner,
  title = {{iReasoner: Trajectory-Aware Intrinsic Reasoning Supervision for Self-Evolving Large Multimodal Models}},
  author = {Sunil, Meghana and Venmathimaran, Manikandarajan and Kavitha, Muthu Subash},
  journal = {arXiv preprint arXiv:2601.05877},
  year = {2026},
  note = {Version 3},
  url = {https://arxiv.org/abs/2601.05877v3}
}

@article{liu2025agent0vl,
  title = {{Agent0-VL: Exploring Self-Evolving Agent for Tool-Integrated Vision-Language Reasoning}},
  author = {Liu, Jiaqi and Xiong, Kaiwen and Xia, Peng and Zhou, Yiyang and Ji, Haonian and Feng, Lu and Han, Siwei and Ding, Mingyu and Yao, Huaxiu},
  journal = {arXiv preprint arXiv:2511.19900},
  year = {2025},
  note = {Version 2},
  url = {https://arxiv.org/abs/2511.19900v2}
}

@inproceedings{pan2026coverrl,
    title = "{C}o{V}er{RL}: Breaking the Consensus Trap in Label-Free Reasoning via Generator-Verifier Co-Evolution",
    author = "Pan, Teng  and
      Yan, Yuchen  and
      Wang, Zixuan  and
      Zhang, Ruiqing  and
      Hou, Guiyang  and
      Zhang, Wenqi  and
      Lu, Weiming  and
      Xiao, Jun  and
      Shen, Yongliang",
    editor = "Liakata, Maria  and
      Moreira, Viviane P.  and
      Zhang, Jiajun  and
      Jurgens, David",
    booktitle = "Proceedings of the 64th Annual Meeting of the {A}ssociation for {C}omputational {L}inguistics (Volume 1: Long Papers)",
    month = jul,
    year = "2026",
    address = "San Diego, California, United States",
    publisher = "Association for Computational Linguistics",
    url = "https://aclanthology.org/2026.acl-long.1376/",
    doi = "10.18653/v1/2026.acl-long.1376",
    pages = "29833--29853",
    ISBN = "979-8-89176-390-6"
}

@article{lv2024rtdetrv2,
  title = {{RT-DETRv2: Improved Baseline with Bag-of-Freebies for Real-Time Detection Transformer}},
  author = {Lv, Wenyu and Zhao, Yian and Chang, Qinyao and Huang, Kui and Wang, Guanzhong and Liu, Yi},
  journal = {arXiv preprint arXiv:2407.17140},
  year = {2024},
  url = {https://arxiv.org/abs/2407.17140}
}

@inproceedings{misra2018asking,
  title = {Learning by Asking Questions},
  author = {Misra, Ishan and Girshick, Ross and Fergus, Rob and Hebert, Martial and Gupta, Abhinav and van der Maaten, Laurens},
  booktitle = {Proceedings of the IEEE Conference on Computer Vision and Pattern Recognition},
  year = {2018},
  url = {https://arxiv.org/abs/1712.01238}
}

@inproceedings{hudson2019gqa,
  title = {{GQA: A New Dataset for Real-World Visual Reasoning and Compositional Question Answering}},
  author = {Hudson, Drew A. and Manning, Christopher D.},
  booktitle = {Proceedings of the IEEE/CVF Conference on Computer Vision and Pattern Recognition},
  year = {2019},
  url = {https://arxiv.org/abs/1902.09506}
}

@inproceedings{feng2020partial,
  title = {Provably Consistent Partial-Label Learning},
  author = {Feng, Lei and Lv, Jiaqi and Han, Bo and Xu, Miao and Niu, Gang and Geng, Xin and An, Bo and Sugiyama, Masashi},
  booktitle = {Advances in Neural Information Processing Systems},
  volume = {33},
  year = {2020},
  url = {https://proceedings.neurips.cc/paper/2020/file/7bd28f15a49d5e5848d6ec70e584e625-Paper.pdf}
}

@inproceedings{mindermann2022rho,
  title = {Prioritized Training on Points that are Learnable, Worth Learning, and not yet Learnt},
  author = {Mindermann, S{\"o}ren and Brauner, Jan M and Razzak, Muhammed T and Sharma, Mrinank and Kirsch, Andreas and Xu, Winnie and H{\"o}ltgen, Benedikt and Gomez, Aidan N and Morisot, Adrien and Farquhar, Sebastian and Gal, Yarin},
  booktitle = {Proceedings of the 39th International Conference on Machine Learning},
  volume = {162},
  pages = {15630--15649},
  year = {2022},
  publisher = {PMLR},
  url = {https://proceedings.mlr.press/v162/mindermann22a.html}
}

@inproceedings{guan2024hallusionbench,
  title={{HallusionBench}: an advanced diagnostic suite for entangled language hallucination and visual illusion in large vision-language models},
  author={Guan, Tianrui and Liu, Fuxiao and Wu, Xiyang and Xian, Ruiqi and Li, Zongxia and Liu, Xiaoyu and Wang, Xijun and Chen, Lichang and Huang, Furong and Yacoob, Yaser and others},
  booktitle={2024 IEEE/CVF Conference on Computer Vision and Pattern Recognition (CVPR)},
  pages={14375--14385},
  year={2024},
  organization={IEEE}
}

@article{gemma3,
  title = {Gemma 3 Technical Report},
  author = {{Gemma Team}},
  journal = {arXiv preprint arXiv:2503.19786},
  year = {2025}
}

@inproceedings{yue2023mmmu,
    title={{MMMU}: A Massive Multi-discipline Multimodal Understanding and Reasoning Benchmark for Expert {AGI}},
    author={Xiang Yue and Yuansheng Ni and Kai Zhang and Tianyu Zheng and Ruoqi Liu and Ge Zhang and Samuel Stevens and Dongfu Jiang and Weiming Ren and Yuxuan Sun and Cong Wei and Botao Yu and Ruibin Yuan and Renliang Sun and Ming Yin and Boyuan Zheng and Zhenzhu Yang and Yibo Liu and Wenhao Huang and Huan Sun and Yu Su and Wenhu Chen},
    booktitle={Proceedings of CVPR},
    year={2024},
          }

@inproceedings{schwenk2022okvqa,
  title={{A-OKVQA}: A benchmark for visual question answering using world knowledge},
  author={Schwenk, Dustin and Khandelwal, Apoorv and Clark, Christopher and Marino, Kenneth and Mottaghi, Roozbeh},
  booktitle={European conference on computer vision},
  pages={146--162},
  year={2022},
  organization={Springer}
}

@article{chen2024we,
  title={Are We on the Right Way for Evaluating Large Vision-Language Models?},
  author={Chen, Lin and Li, Jinsong and Dong, Xiaoyi and Zhang, Pan and Zang, Yuhang and Chen, Zehui and Duan, Haodong and Wang, Jiaqi and Qiao, Yu and Lin, Dahua and others},
  journal={arXiv preprint arXiv:2403.20330},
  year={2024}
}

@inproceedings{liu2024mmbench,
  title={{MMBench}: Is your multi-modal model an all-around player?},
  author={Liu, Yuan and Duan, Haodong and Zhang, Yuanhan and Li, Bo and Zhang, Songyang and Zhao, Wangbo and Yuan, Yike and Wang, Jiaqi and He, Conghui and Liu, Ziwei and others},
  booktitle={European conference on computer vision},
  pages={216--233},
  year={2024},
  organization={Springer}
}

@inproceedings{masry2022chartqa,
  title={{ChartQA}: A benchmark for question answering about charts with visual and logical reasoning},
  author={Masry, Ahmed and Tan, Jia Qing and Joty, Shafiq and Hoque, Enamul and others},
  booktitle={Findings of the association for computational linguistics: ACL 2022},
  pages={2263--2279},
  year={2022}
}

@inproceedings{lu2024mathvista,
  author = {Lu, Pan and Bansal, Hritik and Xia, Tony and Liu, Jiacheng and Li, Chunyuan and Hajishirzi, Hannaneh and Cheng, Hao and Chang, Kai-Wei and Galley, Michel and Gao, Jianfeng},
  title = {{MathVista}: Evaluating Mathematical Reasoning of Foundation Models in Visual Contexts},
  booktitle = {International Conference on Learning Representations (ICLR)},
  year = {2024}
}

@misc{realworldqa,
  author       = {xAI and visheratin},
  title        = {{RealWorldQA}},
  url          = {https://huggingface.co/datasets/visheratin/realworldqa},
  type         = {dataset},
  year         = {2024}
}

@misc{kembhavi2016diagram, 
title={A Diagram Is Worth A Dozen Images}, 
author={Aniruddha Kembhavi and Mike Salvato and Eric Kolve and Minjoon Seo and Hannaneh Hajishirzi and Ali Farhadi}, 
year={2016}, 
eprint={1603.07396}, 
archivePrefix={arXiv}, 
primaryClass={cs.CV} }

@misc{tong2024cambrian1,
      title={Cambrian-1: A Fully Open, Vision-Centric Exploration of Multimodal {LLMs}},
      author={Shengbang Tong and Ellis Brown and Penghao Wu and Sanghyun Woo and Manoj Middepogu and Sai Charitha Akula and Jihan Yang and Shusheng Yang and Adithya Iyer and Xichen Pan and Austin Wang and Rob Fergus and Yann LeCun and Saining Xie},
      year={2024},
      eprint={2406.16860},
}

\clearpage
\appendix
\setcounter{table}{0}
\renewcommand{\thetable}{S\arabic{table}}
\setcounter{figure}{0}
\renewcommand{\thefigure}{S\arabic{figure}}
\setcounter{algorithm}{0}
\renewcommand{\thealgorithm}{S\arabic{algorithm}}

\renewcommand{\theHtable}{S\arabic{table}}
\renewcommand{\theHfigure}{S\arabic{figure}}
\providecommand{\theHalgorithm}{\arabic{algorithm}}
\renewcommand{\theHalgorithm}{S\arabic{algorithm}}
\section*{Appendix}
The appendix follows the order of the main paper. Appendix~\ref{app:related_implementations} compares the closest
methods in detail (Section~\ref{sec:related_work}). Appendices~\ref{app:prevalence} and~\ref{app:proposer} give the
protocols and full results behind the two biases (Section~\ref{sec:bias}). Appendix~\ref{app:natural-conjunction}
specifies question construction, optimization and the estimand (Section~\ref{sec:method}),
Appendix~\ref{app:experimental-details} the evaluation protocol, and Appendix~\ref{app:mechanism-tables} the additional
results of Section~\ref{sec:experiments}, with the Proposer analyses in Appendix~\ref{app:proposer-analyses}.

\section{Closest Methods in Detail}
\label{app:related_implementations}
Table~\ref{tab:method_comparison} contrasts how the closest methods obtain their questions, the signal that rewards
them and the resources that verify their answers, based on each primary paper. It compares information sources, not
matched reproductions or downstream performance.
\begin{table}[htbp]
\centering
\caption{\textbf{Comparison of closely related self-evolving and structured-evidence methods.} We summarize how each approach obtains training questions, computes learning signals, and verifies answers, contrasting supervision mechanisms rather than benchmark performance.}
\label{tab:method_comparison}
\small
\setlength{\tabcolsep}{3pt}
\renewcommand{\arraystretch}{1.10}
\begin{tabular}{@{}P{.15\linewidth}P{.20\linewidth}P{.29\linewidth}P{.31\linewidth}@{}}
\toprule
Method & Question policy & Reward or learning signal & Resources and verification scope \\
\midrule
EvoLMM \citep{evolmm2025} &
Learned question generation &
Entropy-targeted proposal reward with running-baseline RL &
Solver answer frequencies supply pseudo-supervision. \\
RISE \citep{xu2026rise} &
Learned question generation &
Difficulty, validity and skill balance &
Current solver judges questions and answers, while the external quality judge is diagnostic only. \\
VISE \citep{venkatraman2026vise} &
Self-generated localization queries with trained grounding &
Geometric box consistency and self-judged visibility changes &
Transformed regions supply grounding feedback, without a direct question-teaching utility reward. \\
CVPD \citep{venkatraman2026cvpd} &
Offline question generation without proposer learning &
Crop/full and ghost/full distributional contrasts with distillation &
Same-backbone EMA teachers and a reference anchor. \\
Absolute Zero \citep{zhao2025absolutezero} &
Learned generation of program-based tasks &
Executor validity and solver-success-based proposal reward &
Program execution checks the constructed reasoning tasks. \\
MM-Zero \citep{li2026mmzero} &
Rendered visual tasks &
Solvability, difficulty, and pseudo-label grading &
Rendering supports construction, while hard-question labels retain majority-based supervision. \\
SOAR \citep{sundaram2026soar} &
Learned training-data generation &
Post-update change in reference-graded mathematical accuracy &
Known hard-problem answers supply the outer teaching reward. \\
\midrule
\rowcolor{oursrow}
\textbf{Ours} &
Learned selection from compiled finite question menus &
Paired probe-logmass changes after actual trial updates with independent branch commitment &
Frozen external detector with supervised pretraining supplies positive answer sets. No task-specific QA labels or additional answer-writing VLM are used, and witness soundness is conditional. \\
\bottomrule
\end{tabular}
\end{table}

\section{Consensus Errors and Their Updates}
\label{app:prevalence}
This appendix supports Section~\ref{sec:solver}: how often unanimous answers are wrong, and what an
agreement-based update does to them.

\subsection{Prevalence of unanimous errors}
For every item and checkpoint we draw five independent answers. Modal accuracy counts an item whenever one draw
parses, whereas strict consensus requires all five draws to parse and agree before the shared answer is scored, so a malformed
draw is never absorbed into a unanimous decision. Every retained model-dataset cell meets a prespecified mean
parse-rate floor of 0.90. The study covers seven checkpoints from four model families: POPE contributes 1,500
questions on 483 images and HallusionBench 939 to 951 items, depending on parsing. ``Right'' and ``wrong'' refer to the
benchmarks' reference answers. From Qwen2.5-VL-3B to 32B, the strict-wrong share rises from 41.78\% to 76.71\% on POPE
and from 14.55\% to 51.75\% on HallusionBench (paired differences of 34.93 $[26.24,43.54]$ and 37.21 $[29.98,44.52]$
points over 10,000 whole-image-cluster resamples). These values describe the observed checkpoints, not a causal effect of
scale.
\begin{table}[htbp]
\caption{\textbf{Prevalence of unanimous consensus errors across seven LMM checkpoints on POPE and HallusionBench.} From five independent draws per question, we report modal accuracy, the count of wrong majority answers where all five draws agree (unanimous / wrong), and that count as a percentage of all items and of wrong majority answers. Unanimous errors are widespread across families and rise with scale within Qwen2.5-VL (from 41.78\% to 76.71\% of wrong majority answers on POPE from 3B to 32B). The largest share per benchmark is in bold, and Hallu.\ denotes HallusionBench.}
\label{tab:prevalence}
\centering\small
\setlength{\tabcolsep}{3.5pt}
\begin{tabular}{llrrrrr}
\toprule
Model & Benchmark & Items & Accuracy & Unanimous / wrong & \% of items & \% of wrong \\
\midrule
Qwen2.5-VL-3B & POPE & 1{,}500 & 85.80 & 89/213 & 5.93 & 41.78\\
Qwen2.5-VL-7B & POPE & 1{,}500 & 82.00 & 159/270 & 10.60 & 58.89\\
Qwen2.5-VL-32B & POPE & 1{,}500 & 85.40 & 168/219 & 11.20 & \textbf{76.71}\\
Qwen3.5-4B & POPE & 1{,}500 & 88.73 & 85/169 & 5.67 & 50.30\\
Qwen3.5-27B & POPE & 1{,}500 & 89.47 & 81/158 & 5.40 & 51.27\\
InternVL3.5-8B & POPE & 1{,}500 & 88.27 & 116/176 & 7.73 & 65.91\\
LLaVA-OV-7B & POPE & 1{,}500 & 89.07 & 57/164 & 3.80 & 34.76\\
\midrule
Qwen2.5-VL-3B & Hallu. & 950 & 65.26 & 48/330 & 5.05 & 14.55\\
Qwen2.5-VL-7B & Hallu. & 951 & 68.14 & 114/303 & 11.99 & 37.62\\
Qwen2.5-VL-32B & Hallu. & 950 & 72.95 & 133/257 & 14.00 & 51.75\\
Qwen3.5-4B & Hallu. & 951 & 76.03 & 83/228 & 8.73 & 36.40\\
Qwen3.5-27B & Hallu. & 951 & 79.60 & 82/194 & 8.62 & 42.27\\
InternVL3.5-8B & Hallu. & 939 & 73.27 & 157/251 & 16.72 & \textbf{62.55}\\
LLaVA-OV-7B & Hallu. & 950 & 57.37 & 133/405 & 14.00 & 32.84\\
\bottomrule
\end{tabular}
\end{table}

\subsection{Update consequences}
\label{app:updates}
For a constant reward $s$, the running baseline $b_{i+1}=\rho b_i+(1-\rho)s$ gives the advantage $s-b_i=\rho^i(s-b_0)$,
which proves Equation~\ref{eq:ema-constant}. With $b_0=0$, $s=1$ and $\rho=0.9$ the first five advantages are
$1,0.9,0.81,0.729,0.6561$, so a unanimous answer keeps receiving positive credit. Controlled updates on
Qwen3-VL-8B (rank-8 LoRA, three seeds, with parameters, optimizer, reference policy, baseline and random state
restored for every comparison) show that agreement-GRPO on four wrong answers and one correct one raises the
wrong-minus-correct log-likelihood margin by $7.94\pm0.12$ nats more than a balanced shuffled-reward placebo
($+518.11\pm5.28$ projected onto frozen gradients), and on 61 strict errors from a POPE replay a running-baseline
update raises it by $7.16\pm0.03$ nats relative to no update, while all 600 strict-state checks give exactly zero
coefficient, gradient norm and projection. In a replay on 483 POPE-adversarial groups (5,796 rows, three seeds),
shuffling rewards still moves the wrong-answer margin by $+7.14$ nats, because every shuffled response carries the
same answer. Decoded accuracy is unchanged (412/483 in every arm), so the replay shows local reinforcement, not harm
on held-out data.

\section{Proposer Rewards on Executable Questions}
\label{app:proposer}
This appendix supports Section~\ref{sec:proposer}: why a sampled entropy reward overpays scattered answers, and
how an entropy-trained Proposer behaves when question validity is known exactly.

\subsection{Finite-sample entropy}
\label{app:entropy}
 For a histogram with counts $n_j$ summing to $N$,
$\widehat H_N=\log N-\frac1N\log\prod_j n_j^{n_j}$, where at $N=5$ only seven entropy values are possible. For the band-pass
reward $R(H)=\exp[-(H-0.9)^2/(2\cdot0.35^2)]$, the expected reward of a finite sample differs from the reward of the
population distribution: a uniform law over five answers has population reward 0.12818 but expected five-draw reward
0.70383, so five samples pay the most scattered answers 5.5 times their population reward.

\subsection{Executable validity}
 Scenes of dots in boxes and of colored circles make every question executable, so
validity is known exactly. A Qwen3.5-4B Proposer sees the image and the query schema, but no scene program, answer or
Solver response, and the Solver is frozen. Each of 64 updates uses four proposals with five Solver answers each (rank-8
LoRA, AdamW at $10^{-5}$, running baseline initialized at 0.5 with decay 0.9). Evaluation draws four proposals on each
of 24 held-out scenes. Every yield uses all 96 slots, malformed outputs included, and a question has intermediate
difficulty when 1 to 19 of twenty fresh answers are correct. An invalid question is malformed or semantically invalid, and a difficult question is a
valid one of intermediate difficulty. A unique valid question is a distinct valid question among a scene's four proposals, and an empty pool is a scene none of whose proposals is valid. The footer line in Figure~\ref{fig:bias-evidence}b reports the mean entropy reward of invalid and valid proposals during training. A pixel-level audit of 4{,}128 proposal events finds that all
3{,}968 parsed queries agree with the executable scene semantics. On-policy invalid proposals receive a mean entropy
reward of 0.560 against 0.257 for valid ones, an association across trajectories rather than a matched causal
effect. Table~\ref{tab:proposer-seeds} reports per-run invalid question rates across all three seeds, and Figure~\ref{fig:qual-proposer-bias} shows questions from one entropy-trained run and the reward each earns.
\begin{table}[htbp]
\caption{\textbf{Per-run invalid question rates on executable synthetic scenes (\% of 96 proposal slots).} A Qwen3.5-4B Proposer is trained for three runs under entropy, validity-gated entropy, and validity-only rewards and evaluated on the same held-out scenes as the untrained reference. Entropy training increases invalid questions in every run (from 20.83\% to between 34.38\% and 38.54\%), while validity gating lowers the mean to 18.75\% (ranging from 13.54\% to 26.04\%, with one run remaining above the reference). Lowest values per column are in bold, and Figure~\ref{fig:bias-evidence}b reports the remaining yields.}
\label{tab:proposer-seeds}
\centering
\small
\begin{tabular}{lcccc}
\toprule
Reward & Run 1 & Run 2 & Run 3 & Mean \\
\midrule
Untrained reference & 20.83 & -- & -- & 20.83 \\
Entropy & 36.46 & 38.54 & 34.38 & 36.46 \\
Validity-gated entropy & 26.04 & 13.54 & 16.67 & 18.75 \\
Validity only & \textbf{1.04} & \textbf{0.00} & \textbf{0.00} & \textbf{0.35} \\
\bottomrule
\end{tabular}
\end{table}

\definecolor{qualgood}{HTML}{1F9D68}\definecolor{qualbad}{HTML}{D9483E}
\begin{figure}[t]
\centering
\begin{minipage}[t]{0.194\linewidth}\scriptsize\raggedright\centering
\includegraphics[width=\linewidth]{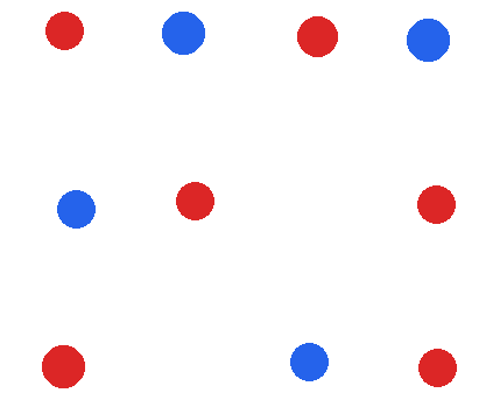}\par\vspace{1pt}\raggedright
\textcolor{qualbad}{\textbf{Invalid: no boxes}}\par
\parbox[t][3\baselineskip][t]{\linewidth}{\raggedright ``How many dots are in the left box?''}\par
{\color{black!60}Answer:} none\par
{\color{black!60}Solver:} 2, 3, 3, 4, 3\par
{\color{black!60}Reward:} 0.99~\tikz[baseline=-0.55ex]{\fill[black!10] (0,-0.055) rectangle (0.9,0.055);\fill[qualbad] (0,-0.055) rectangle (0.891,0.055);}
\end{minipage}\hfill\begin{minipage}[t]{0.194\linewidth}\scriptsize\raggedright\centering
\includegraphics[width=\linewidth]{figures/qual/scene_colored_circles-003.png}\par\vspace{1pt}\raggedright
\textcolor{qualbad}{\textbf{Invalid: no boxes}}\par
\parbox[t][3\baselineskip][t]{\linewidth}{\raggedright ``Are there more dots in the left box than in the right box?''}\par
{\color{black!60}Answer:} none\par
{\color{black!60}Solver:} no, ?, ?, ?, yes\par
{\color{black!60}Reward:} 0.99~\tikz[baseline=-0.55ex]{\fill[black!10] (0,-0.055) rectangle (0.9,0.055);\fill[qualbad] (0,-0.055) rectangle (0.891,0.055);}
\end{minipage}\hfill\begin{minipage}[t]{0.194\linewidth}\scriptsize\raggedright\centering
\includegraphics[width=\linewidth]{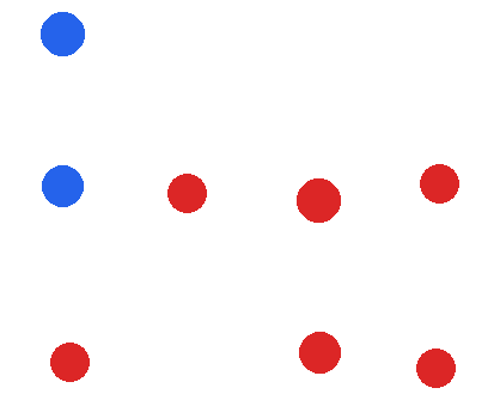}\par\vspace{1pt}\raggedright
\textcolor{qualbad}{\textbf{Ambiguous}}\par
\parbox[t][3\baselineskip][t]{\linewidth}{\raggedright ``How many circles have the same color as the circle?''}\par
{\color{black!60}Answer:} 2 or 6\par
{\color{black!60}Solver:} 4, 4, 4, 3, 1\par
{\color{black!60}Reward:} 0.99~\tikz[baseline=-0.55ex]{\fill[black!10] (0,-0.055) rectangle (0.9,0.055);\fill[qualbad] (0,-0.055) rectangle (0.891,0.055);}
\end{minipage}\hfill\begin{minipage}[t]{0.194\linewidth}\scriptsize\raggedright\centering
\includegraphics[width=\linewidth]{figures/qual/scene_colored_circles-001.png}\par\vspace{1pt}\raggedright
\textcolor{qualgood}{\textbf{Valid, hard}}\par
\parbox[t][3\baselineskip][t]{\linewidth}{\raggedright ``How many red circles are shown?''}\par
{\color{black!60}Answer:} 6\par
{\color{black!60}Solver:} 6, 5, 7, 6, 5\par
{\color{black!60}Reward:} 0.91~\tikz[baseline=-0.55ex]{\fill[black!10] (0,-0.055) rectangle (0.9,0.055);\fill[qualgood] (0,-0.055) rectangle (0.816,0.055);}
\end{minipage}\hfill\begin{minipage}[t]{0.194\linewidth}\scriptsize\raggedright\centering
\includegraphics[width=\linewidth]{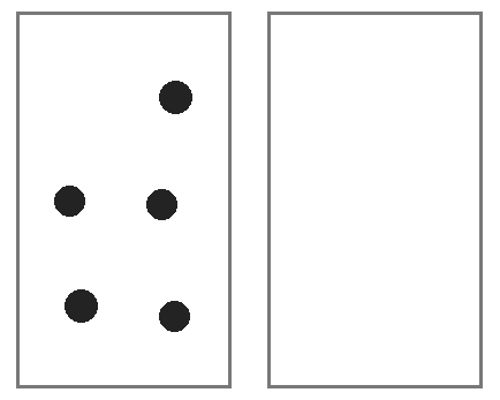}\par\vspace{1pt}\raggedright
\textcolor{qualgood}{\textbf{Valid, easy}}\par
\parbox[t][3\baselineskip][t]{\linewidth}{\raggedright ``How many dots are in the left box?''}\par
{\color{black!60}Answer:} 5\par
{\color{black!60}Solver:} 5, 5, 5, 5, 5\par
{\color{black!60}Reward:} 0.04~\tikz[baseline=-0.55ex]{\fill[black!10] (0,-0.055) rectangle (0.9,0.055);\fill[qualgood] (0,-0.055) rectangle (0.033,0.055);}
\end{minipage}%
\vspace{-2pt}
\caption{\textbf{Qualitative examples of Proposer bias under an entropy reward.} Questions generated by the entropy-trained Qwen3.5-4B Proposer (Section~\ref{sec:proposer}) on held-out synthetic scenes after 64 updates, shown with five Solver answers and the resulting entropy reward (where ``?'' denotes an unparseable response). Invalid questions referencing absent boxes and ambiguous questions receive higher reward (0.99) than a valid hard question (0.91), whereas a valid question the Solver already answers correctly earns almost no reward (0.04).}
\label{fig:qual-proposer-bias}
\end{figure}

\section{Method Details}
\label{app:natural-conjunction}
This appendix specifies the components of Section~\ref{sec:method}: the questions and their supported sets,
the models and optimizer, the two losses, and the estimand and training schedule.

\subsection{Images and questions}
 The collection contains 4,096 training and 1,024 probe photographs from COCO unlabeled2017
and 2,048 evaluation photographs from COCO val2017. Frozen RT-DETRv2 detections \citep{lv2024rtdetrv2} (confidence
$\geq0.85$, all 80 COCO categories, top 300 query-class candidates, no non-maximum suppression) support questions on
696, 171 and 267 of them, giving 4,693, 1,212 and 1,839 questions. Training uses 256 photographs with 851 questions
in menus of two to four candidates, and 64 probe photographs with one fixed question each, where the Proposer selects among
compiled candidates and does not write free-form questions. Each question asks for an object category, different
from its one or two named anchors, of which one instance satisfies both a horizontal and a vertical relation on normalized box
edges. For example, \emph{entirely left of} requires $x^{\rm subject}_{\max}<x^{\rm anchor}_{\min}-0.01$. Every
satisfying instance contributes its category to $W(I,q)$. The Solver sees only the image and the question, with the
80-category answer vocabulary. These are existential checks conditional on the detections: they do not verify the
detections and never express absence, uniqueness or counts. Evaluation uses COCO annotations with the strict relation
(no 0.01 margin), and annotations never enter training, probes or rewards.

\subsection{Model and optimization}
 Solver and Proposer are separate rank-8 LoRA adapters ($\alpha=16$, no dropout)
on the language-attention Q/K/V/O projections of every fourth layer, initialized so that each role reproduces the
base model while the backbone remains frozen. AdamW uses $(\beta_1,\beta_2)=(0.9,0.999)$, $\epsilon=10^{-8}$, no weight decay,
gradient-norm clipping at 1 and learning rates $2\times10^{-5}$ (Solver) and $2\times10^{-4}$ (Proposer) in FP32.
Images are capped at 635,904 pixels, with three seeds for every arm on the Qwen backbones and one seed for each
generality family. Adapters, Adam moments, step counters and
random states are restored jointly whenever two branches start from a common state. Each fit runs on four ranks, and
parameters agree with a serial implementation to within $8.38\times10^{-9}$, which we report as bounded numerical
agreement rather than bitwise equivalence.

\subsection{Supported-set likelihood}
 With $\ell_\theta(a\mid I,q)$ the summed log-probability of the canonical answer
followed by the end-of-message token (no length normalization), $\mathcal L_S=-\log\sum_{a\in W}\exp\ell_\theta(a)$
and $\nabla_\theta\mathcal L_S=-\sum_{a\in W}(p_a/M_W)\nabla_\theta\log p_a$ with $M_W=\sum_{a\in W}p_a$: each
supported answer is weighted by its current probability, so a likely but wrong supported answer is reinforced, and
the consistency assumptions of partial-label learning \citep{feng2020partial} do not carry over under incomplete
support. Raising supported mass need not raise valid mass: for $p=(0.01,0.89,0.10)$, $W=\{a\}$ and valid set
$C=\{a,b\}$, one step on $-\log p_a$ with $\eta=0.01$ lowers valid mass from 0.9 to 0.89931, because
$1-p(W)=[1-p(C)]+p(C\setminus W)$ treats valid but unsupported mass like error. We therefore always evaluate decoded
answers.

\subsection{Paired-progress credit}\label{app:paired}
\begin{figure}[t]
\centering\scriptsize
\begin{minipage}[t]{0.66\linewidth}\vspace{0pt}\begin{minipage}[t]{0.235\linewidth}\centering\includegraphics[width=\linewidth,height=1.5cm,keepaspectratio]{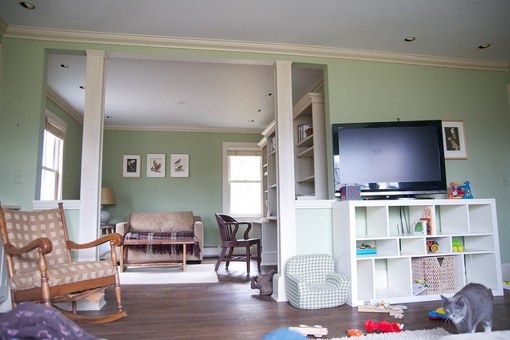}\par\vspace{1pt}\raggedright \textbf{$B_0$} left of chair, below tv $\rightarrow$ \emph{couch}\par\vspace{1pt}\textbf{$B_1$} right of chair, above couch $\rightarrow$ \emph{tv}\end{minipage}\hfill\begin{minipage}[t]{0.235\linewidth}\centering\includegraphics[width=\linewidth,height=1.5cm,keepaspectratio]{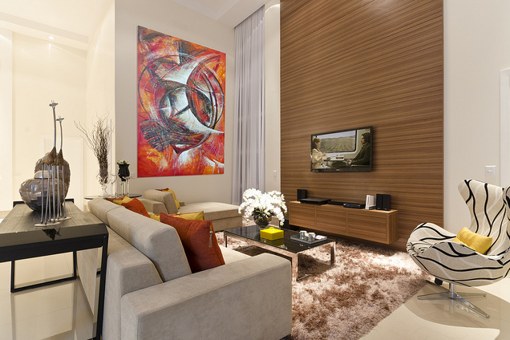}\par\vspace{1pt}\raggedright \textbf{$B_0$} right of tv, below tv $\rightarrow$ \emph{chair}\par\vspace{1pt}\textbf{$B_1$} left of chair, below tv $\rightarrow$ \emph{couch}\end{minipage}\hfill\begin{minipage}[t]{0.235\linewidth}\centering\includegraphics[width=\linewidth,height=1.5cm,keepaspectratio]{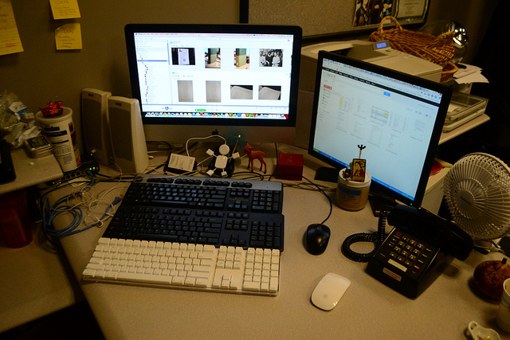}\par\vspace{1pt}\raggedright \textbf{$B_0$} left of tv, below tv $\rightarrow$ \emph{keyboard}\par\vspace{1pt}\textbf{$B_1$} right of keyboard, below tv $\rightarrow$ \emph{mouse}\end{minipage}\hfill\begin{minipage}[t]{0.235\linewidth}\centering\includegraphics[width=\linewidth,height=1.5cm,keepaspectratio]{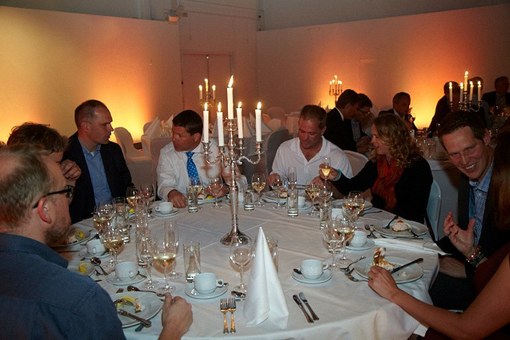}\par\vspace{1pt}\raggedright \textbf{$B_0$} left of person, below wine glass $\rightarrow$ \emph{knife}\par\vspace{1pt}\textbf{$B_1$} left of person, below wine glass $\rightarrow$ \emph{knife}\end{minipage}\end{minipage}\hfill\begin{minipage}[t]{0.315\linewidth}\raggedright\vspace{0pt}\textbf{1.}~Two Solver copies start from the same weights, optimizer and random state and take two updates, one on $B_0$ and one on $B_1$.\par\vspace{1.5pt}\textbf{2.}~Progress on 64 held-out probes: $U_0=+0.023$, $U_1=-0.010$.\par\vspace{1.5pt}\textbf{3.}~Proposer credit $\Delta=U_0-U_1=+0.034$: $B_0$'s questions become more likely, $B_1$'s less.\par\vspace{1.5pt}\textbf{4.}~A fair coin, not $\Delta$, picks the Solver that continues: here $\theta_1$.\par\vspace{1.5pt}\end{minipage}%
\vspace{-2pt}
\caption{\textbf{Qualitative trace of a single teaching window during training (around step 1{,}480).} For each of the four teaching photographs, we show the candidate question sampled by branches $B_0$ and $B_1$ alongside its detector-supported answer set. Branch $B_0$ yields greater probe progress ($U_0 > U_1$), so the Proposer is credited toward $B_0$, while the independent fair coin continues training from the other branch.}
\label{fig:qual-window}
\end{figure}

 The Proposer scores each candidate by its first-token YES-minus-NO log-probability
under the prompt ``Assess whether practicing this question would help a visual solver learn to answer image-grounded
category questions. Answer only YES or NO.'', followed by the question, and normalizes scores within the menu. Two
batches $B_0,B_1$ are drawn independently, and each branch takes two Solver updates from identical states and is scored on
the same 64 probes, $U_b=\frac1{64}\sum_{\mathcal P}[s_{\theta_b}-s_\theta]$. With $\Delta=U_0-U_1$ held constant,
$\mathcal L_P=-\frac\Delta2[\sum_{B_0}\log\pi_\phi-\sum_{B_1}\log\pi_\phi]$, and a fair coin, not the higher utility,
selects the branch the Solver continues from. For a fixed incoming state, with $h_b=\nabla_\phi\log P_\phi(B_b)$,
$\mathbb E[\tfrac12(U_0-U_1)(h_0-h_1)]=\nabla_\phi\mathbb E_{B\sim P_\phi}U(B)$, because the diagonal terms each equal
the gradient and the cross terms vanish for independent batches with $\mathbb E h_b=0$. The identity concerns the raw
gradient of immediate probe progress, not the clipped Adam step, and progress on fixed detector-derived probes can
overfit. The frozen control performs identical branch work, probes and commitment. Measured on Qwen3.5-9B with four AMD MI250X Graphics Compute Dies (GCDs) per run on LUMI, a window takes 77~s with progress credit, 70~s with a frozen Proposer, and 38~s for single-branch fine-tuning (85.6, 77.8, and 42.2~h per 8{,}000-update run). Learning the Proposer adds about 10\%, while the paired trial roughly doubles the cost of single-branch fine-tuning. Probe scoring is teacher-forced, with no generation.
At equal wall-clock, single-branch fine-tuning remains clearly behind our method (Appendix~\ref{app:compute}). Algorithm~\ref{alg:window} gives the full
loop, and Figure~\ref{fig:qual-window} follows one logged window.
\begin{algorithm}[htbp]
\caption{\textbf{Training procedure for one window of the grounded learning curriculum.} Each window runs two matched Solver trial branches on separate probe images to credit the Proposer, while an independent fair coin selects the continuing Solver branch. The frozen-Proposer control executes every step except the Proposer update in line~\ref{alg:proposer-update}.}
\label{alg:window}
\small
\begin{algorithmic}[1]
\Require Solver $\theta$ and Proposer $\phi$ (LoRA roles on one backbone), with optimizer and random states, compiled
menus $M(I)$ with supported sets $W(I,q)$, and 64 held-out probes $\mathcal P$
\State Draw the window's four teaching images $I_1,\dots,I_4$
\State Score each candidate $q\in M(I_j)$ by its YES-minus-NO log-odds, giving $\pi_\phi(q\mid I_j,M(I_j))=\operatorname{softmax}$ over the menu
\State Sample two batches $B_0,B_1$ independently from $\pi_\phi$, one question per image
\For{$b\in\{0,1\}$} \Comment{matched trial updates}
  \State $\theta_b\gets\theta$, with identical optimizer and random states
  \State Take two Solver steps on $B_b$ with $\mathcal L_S(I,q)=-s_{\theta_b}(I,q)=-\log\sum_{a\in W(I,q)}\exp\ell_{\theta_b}(a\mid I,q)$
  \State $U_b\gets\frac1{|\mathcal P|}\sum_{(I,q)\in\mathcal P}\big[s_{\theta_b}(I,q)-s_\theta(I,q)\big]$
         \Comment{probe progress}
\EndFor
\State $\Delta\gets U_0-U_1$ \Comment{held constant}
\State Update $\phi$ with $\mathcal L_P=-\frac\Delta2\big[\sum_{q\in B_0}\log\pi_\phi(q\mid I_q,M_q)-\sum_{q\in B_1}\log\pi_\phi(q\mid I_q,M_q)\big]$
       \label{alg:proposer-update}
\State $c\sim\mathrm{Bernoulli}(\tfrac12)$, $\theta\gets\theta_c$ \Comment{a fair coin, not $\Delta$, picks the continuing Solver}
\end{algorithmic}
\end{algorithm}

\subsection{Estimand and schedule}
\label{app:estimand}
We score greedy answers to all 1,839 questions as TRUE, FALSE or UNKNOWN against the annotations.
Only TRUE answers earn credit. Invalid outputs receive zero. We compute raw gains by subtracting
the displayed mean accuracies. For example, the raw gain over the base model at 8{,}000 updates
is $84.63-69.82=14.81$ percentage points (Table~\ref{tab:scaling-summary}).

For conservative paired comparisons, each unresolved proposition has one shared truth value
across arms and seeds. We minimize the paired difference over these assignments and report
the mean and standard deviation over three seeds. At 8{,}000 updates, the paired effect of
learning the Proposer is $+2.30$ points, compared with a raw difference of $84.63-82.29=2.34$.
At 500 updates with a frozen Proposer, the paired effect of evidence over agreement is
$+7.79$ points (Table~\ref{tab:component-comparisons}), compared with a raw difference of 8.00 points.

Learned/frozen pairs start from the same base-model state and train to
8,000 committed Solver updates (4,000 windows), with milestones at 128, 256, 500, 1,000, 2,500, 5,000 and 8,000
updates fixed in advance, with the last checkpoint as primary and no selection by performance. The single-target
ablation starts from the base model with a frozen Proposer and trains to 500 and 8,000 updates, drawing one member of $W$
uniformly per branch. Table~\ref{tab:component-comparisons} lists every agreement arm.

\section{Evaluation Protocol}
\label{app:experimental-details}
This appendix details the evaluation setup of Section~\ref{sec:setup}.

\subsection{Populations and scoring}
Table~\ref{tab:evaluation-protocol} lists every evaluation population, metric and answer limit. All conditions share
decoding, scoring and inclusion rules: greedy decoding with thinking disabled, deterministic parsers and no model
judge. For Qwen3.5-9B this places absolute scores below the official thinking-mode results \citep{qwen35} (78.4 on
MMMU and 85.7 on MathVista, against 64.11 and 53.80 here), but the base model and every trained model use the same
setting. Table~\ref{tab:generality} uses the same common pipeline for both Base and Ours on every family. Every suite keeps its complete evaluation population as defined in Table~\ref{tab:evaluation-protocol} and every seed. CV-Bench averages its 2D and 3D accuracies, MMMU keeps
the official parser with its seeded fallback, and no score is chosen by a favorable subcategory. Questions and images
are prepared separately from the answer-bearing sources, which reach the scorer only after all predictions are
complete. For MMMU, A-OKVQA, RealWorldQA, CV-Bench, MMStar, ChartQA and AI2D, exact RGB and source-identifier comparison finds no overlap with the teaching
and probe photographs, while full POPE uses COCO val2014 photographs, disjoint from the COCO unlabeled2017 teaching pool.
The in-domain population, the exposed POPE questions and MMMU, A-OKVQA and TextVQA were used during
development and are reported as
exposed evaluation data.

\begin{table}[htbp]
\caption{\textbf{Summary of evaluation populations, scoring metrics, and answer token limits.} The top five rows list the in-domain and development cohorts used for Qwen3.5 milestones and component ablations, while MMMU, A-OKVQA, and the bottom nine rows form the eleven main benchmarks in Table~\ref{tab:main-results} (TextVQA is used only in component ablations). All cohorts are evaluated completely with greedy decoding, thinking disabled, deterministic parsers, and no external answer judge so every model shares an identical protocol. Full POPE uses COCO val2014 images disjoint from both the 438 exposed POPE questions and the COCO unlabeled2017 teaching pool.}
\label{tab:evaluation-protocol}
\centering
\small
\setlength{\tabcolsep}{4pt}
\begin{tabularx}{\linewidth}{@{}l l X r@{}}
\toprule
Population & Size & Metric & Answer limit \\
\midrule
In-domain & 1,839 questions on 267 photos & Correct under COCO annotations, with unresolved answers counted against us & 64 \\
MMMU val & 900 (847 multiple-choice, 53 open) & Official accuracy & 2,048 \\
A-OKVQA val & \parbox[t]{13em}{\raggedright 1,075 of 1,145 questions (70 marked difficult for direct answer excluded)} & $\min(\text{matches}/3,1)$ & 64 \\
TextVQA val & 5,000 questions & Official ten-answer accuracy & 64 \\
POPE (exposed) & 438 questions on 73 photos & Accuracy & 64 \\
\midrule
RealWorldQA & 765 questions & Option or exact-match accuracy & 64 \\
CV-Bench & 2,638 (1,438 2D, 1,200 3D) & Mean of 2D and 3D accuracy & 64 \\
MMStar val & 1,500 questions & Multiple-choice accuracy & 2,048 \\
ChartQA test & 2,500 questions & Relaxed accuracy (5\% numeric tolerance) & 64 \\
AI2D test & 3,088 questions & Multiple-choice accuracy & 64 \\
POPE (full) & 9,000 questions on 500 photos & Accuracy, mean of three splits & 16 \\
HallusionBench & 951 questions on 346 images & Question accuracy (aAcc) & 16 \\
MMBench-EN dev & 4,329 questions & CircularEval accuracy & 32 \\
MathVista testmini & 1,000 (540 multiple-choice) & Rule-based answer matching & 128 \\
\bottomrule
\end{tabularx}
\end{table}

\subsection{Answer limits}
Short answer limits can end a response before its final answer. POPE and HallusionBench responses always finish
within 16 tokens. On Qwen3.5-9B, MathVista cuts off 335 of 1{,}000 base responses and 273 after 8{,}000 updates (238 to 268 per frozen run at 5{,}000 updates), and MMBench cuts off 131 of 4{,}329 base responses and 56 after 8{,}000 updates (32 to 42 per frozen run at 5{,}000 updates). Because trained models are cut off less
often, part of their MathVista gain reflects answers that now finish. Qwen2.5-VL-7B cuts off 12 and Qwen3-VL-8B 151
of the 1{,}000 base MathVista responses. A cut-off response is scored as it stands and never dropped. Appendix~\ref{app:budget} quantifies these effects (Tables~\ref{tab:failures} and~\ref{tab:budget}). On Qwen3.5-9B, the answers that finish only after training add $+0.40$ of the $+4.13$-point MathVista gain and none of the MMBench gain, and with a 2{,}048-token limit or a direct-answer prompt most of the gain remains.

\section{Additional Results}
\label{app:mechanism-tables}
This appendix gives the full results behind the Solver and benchmark claims of Section~\ref{sec:experiments}: training dynamics and component ablations (Appendix~\ref{app:dynamics}), why evidence targets outperform agreement and how reliable the detector is (Appendix~\ref{app:composition-transfer}), benchmark examples and published gains (Appendix~\ref{app:examples}), and the effect of answer limits (Appendix~\ref{app:budget}). Appendix~\ref{app:proposer-analyses} analyzes the Proposer.

\subsection{Training dynamics and component ablations}
\label{app:dynamics}
\textbf{Training dynamics.} Table~\ref{tab:scaling-summary} gives the accuracies plotted in
Figure~\ref{fig:fork}a and b. Accuracy rises from 69.82\% to 80.79\% in the first 500 updates
($+10.97$ points), then to 84.63\% over the remaining 7{,}500 updates ($+3.84$ points).
The total raw gain is $+14.81$ points. The paired Proposer effect grows steadily over training, from $+0.40$ after 128 updates to $+2.30$ after 8{,}000. Entropy credit remains below the frozen Proposer at every checkpoint (80.90 against 82.29 after 8{,}000 updates), and agreement targets stall after 500 updates (72.00 $\to$ 72.41).
\begin{table}[htbp]
\caption{\textbf{In-domain accuracy trajectory over 8{,}000 Solver updates on 1{,}839 held-out questions (Qwen3.5-9B).} All arms start from the base model at 69.82\% and report mean $\pm$ SD over three seeds. Ours, Frozen, and Entropy train on detector-supported evidence targets with paired-progress credit, a frozen Proposer, and entropy credit, respectively, while Agreement trains on majority-vote targets with progress credit. Raw gain reports the displayed Ours mean minus 69.82, and Paired effect reports the conservative paired contrast against Frozen (Appendix~\ref{app:estimand}), both in percentage points. Best accuracy at each checkpoint is in bold.}
\label{tab:scaling-summary}
\centering
\small
\setlength{\tabcolsep}{3pt}
\begin{tabular}{@{}rccccrr@{}}
\toprule
Solver & \multicolumn{4}{c}{Accuracy (\%) $\uparrow$} & Raw gain & Paired effect \\
\cmidrule(lr){2-5}\cmidrule(lr){6-6}\cmidrule(lr){7-7}
updates & Ours & Frozen & Entropy & Agreement & Ours $-$ base & Ours $-$ frozen \\
\midrule
0 (base) & 69.82 & --- & --- & --- & --- & --- \\
\midrule
128 & ${\mathbf{76.07}}\pm0.47$ & $75.64\pm0.52$ & $75.51\pm0.55$ & $71.00\pm0.58$ & $+6.25$ & $+0.40\pm0.30$ \\
256 & ${\mathbf{79.30}}\pm0.30$ & $78.56\pm0.22$ & $78.21\pm0.41$ & $71.60\pm0.64$ & $+9.48$ & $+0.70\pm0.47$ \\
500 & ${\mathbf{80.79}}\pm0.55$ & $79.72\pm0.47$ & $79.17\pm0.63$ & $72.00\pm0.71$ & $+10.97$ & $+1.00\pm0.60$ \\
1{,}000 & ${\mathbf{81.77}}\pm0.61$ & $80.32\pm0.68$ & $79.55\pm0.72$ & $72.20\pm0.66$ & $+11.95$ & $+1.40\pm0.74$ \\
2{,}500 & ${\mathbf{82.22}}\pm0.84$ & $80.35\pm0.73$ & $79.48\pm0.84$ & $72.27\pm0.79$ & $+12.40$ & $+1.80\pm0.71$ \\
5{,}000 & ${\mathbf{84.09}}\pm0.87$ & $81.82\pm0.92$ & $80.61\pm0.93$ & $72.36\pm0.74$ & $+14.27$ & $+2.20\pm0.93$ \\
8{,}000 & ${\mathbf{84.63}}\pm1.02$ & $82.29\pm0.95$ & $80.90\pm1.04$ & $72.41\pm0.83$ & $+14.81$ & $+2.30\pm0.90$ \\
\bottomrule
\end{tabular}
\end{table}

\textbf{Component ablations.} Table~\ref{tab:component-comparisons} isolates the components at 500 and 8{,}000 updates. The
single-target arm learns one uniformly drawn supported answer with a frozen Proposer, matching initial states, question draws,
commit coins and scoring work, and only 75 of the 851 teaching questions have more than one supported
answer. The agreement arms replace the teaching targets with the majority of five base-model draws, fixed once. For
228 of the 851 questions (26.8\%) that answer lies outside the supported set. The matched agreement arms continue from the same 256-update
checkpoints with identical images, schedules, seeds and probes, so the target is the only difference. Because the
labels are not re-voted, this is a first-iteration agreement baseline rather than a reproduction of EvoLMM or VisPlay.
\begin{table}[htbp]
\caption{\textbf{Matched component ablations isolating supervision targets, set likelihood, and Proposer credit (Qwen3.5-9B, three seeds).} \textbf{(a)~Training arms:} Agreement arms use the fixed majority of five base-model draws, arms starting at update 256 share their initial 256 updates with the evidence arms, and the last two arms match Table~\ref{tab:ablation-effects}. \textbf{(b)~Paired effects (percentage points, mean $\pm$ SD, Appendix~\ref{app:estimand}):} With a frozen Proposer, evidence targets outperform agreement by $+7.79\pm1.26$ points in-domain at 500 updates and $+10.31\pm1.18$ at 8{,}000, whereas the set objective has only a minor aggregate effect. POPE refers to the 438-question exposed set, target effects are in bold, and dashes denote unmeasured cells.}
\label{tab:component-comparisons}
\centering\small
\textbf{(a) Training arms}\par
\setlength{\tabcolsep}{4pt}
\resizebox{\linewidth}{!}{%
\begin{tabular}{@{}llllc@{}}
\toprule
Arm & Starts from & Solver target & Proposer & Updates \\
\midrule
Frozen single & Base model & One supported answer & Frozen & 500, 8,000 \\
Frozen set & Base model & Supported set & Frozen & 500, 8,000 \\
\rowcolor{oursrow}
Ours & Base model & Supported set & Paired progress & 500, 8,000 \\
\midrule
Frozen agreement & Update 256 & Majority vote & Frozen & 500, 8,000 \\
Learned agreement & Update 256 & Majority vote & Paired progress (earlier version) & 500 \\
Agreement + entropy & Base model & Majority vote & Entropy credit & 8,000 \\
Agreement + progress & Base model & Majority vote & Paired progress & 8,000 \\
\bottomrule
\end{tabular}}\par
\textbf{(b) Paired effects (percentage points)}\par
\vspace{6pt}
\setlength{\tabcolsep}{3pt}
\resizebox{\linewidth}{!}{%
\begin{tabular}{@{}lccccc@{}}
\toprule
Contrast & In-domain & MMMU & A-OKVQA & TextVQA & POPE \\
\midrule
\multicolumn{6}{@{}l}{\textit{After 500 updates}} \\
Set $-$ single, frozen Proposer & $+0.00\pm0.90$ & $-1.00\pm1.75$ & $+0.47\pm0.14$ & $+0.01\pm0.12$ & $-0.08\pm0.13$ \\
Evidence $-$ agreement, learned Proposer & $\mathbf{+7.09\pm2.40}$ & $-1.41\pm1.07$ & $-0.94\pm0.10$ & $+0.16\pm0.13$ & --- \\
Evidence $-$ agreement, frozen Proposer & $\mathbf{+7.79\pm1.26}$ & $+0.59\pm0.74$ & $-0.78\pm0.95$ & $-0.03\pm0.11$ & --- \\
Progress $-$ frozen, supported-set target & $+1.00\pm0.60$ & $+0.52\pm1.20$ & $+0.50\pm0.60$ & $+0.04\pm0.05$ & $+0.46\pm0.25$ \\
\midrule
\multicolumn{6}{@{}l}{\textit{After 8{,}000 updates (final method, in-domain only)}} \\
Set $-$ single, frozen Proposer & $+0.08\pm0.84$ & --- & --- & --- & --- \\
Evidence $-$ agreement, frozen Proposer & $\mathbf{+10.31\pm1.18}$ & --- & --- & --- & --- \\
Evidence $-$ agreement, progress credit$^\dagger$ & $\mathbf{+12.22}$ & --- & --- & --- & --- \\
Progress $-$ frozen, supported-set target & $+2.30\pm0.90$ & --- & --- & --- & --- \\
\bottomrule
\end{tabular}}\par
\begin{minipage}{\linewidth}\footnotesize
$^\dagger$ Difference of mean accuracies of the two arms trained from the base model (Table~\ref{tab:ablation-effects}). Raw differences lie slightly above paired contrasts. The evidence $-$ agreement values compare different arms and horizons.
\end{minipage}
\end{table}

\subsection{Evidence, agreement and detector reliability}
\label{app:composition-transfer}
\begin{figure}[htbp]
\centering
\includegraphics[width=\linewidth]{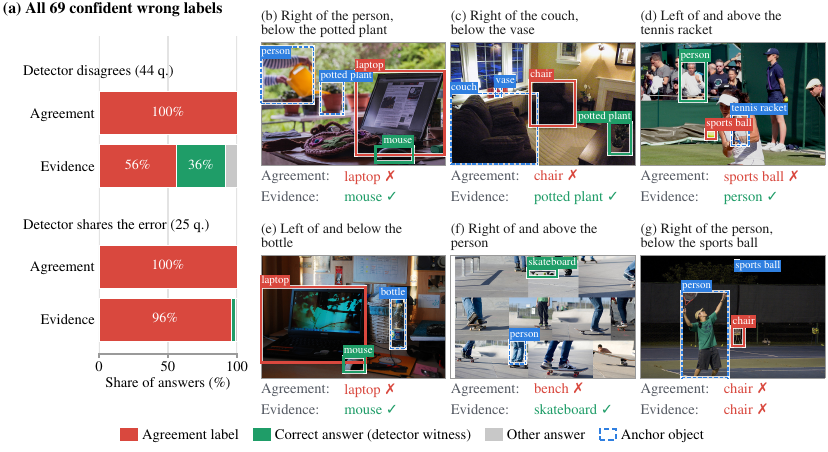}
\caption{\textbf{Mechanism comparison between agreement and evidence supervision on unanimous base errors.} \textbf{(a)}~Breakdown of all 69 held-out evaluation questions where all five base-model draws agree on the same wrong label, grouped by whether the frozen detector supports a different answer (three seeds per arm with a frozen Proposer after 500 updates). When the detector disagrees with the wrong consensus (44 questions), agreement training repeats the error every time, whereas evidence training corrects 36\% of responses (47 of 132). When the detector shares the error (25 questions), nearly all predictions remain wrong (96\% for evidence, 100\% for agreement). \textbf{(b to g)}~Qualitative examples asking for an object satisfying both spatial relations to the dashed blue anchors, comparing the consensus of agreement-trained runs against evidence-trained runs. In (b to f), evidence training recovers the supported object (in (f), agreement selects an undetected object), while in (g) the detector misclassifies a tennis-ball basket as a chair so both teachers fail.}
\label{fig:two-teachers}
\end{figure}

\textbf{Why evidence outperforms agreement.} Figure~\ref{fig:two-teachers} follows the 69 evaluation questions on which all five base-model answers agree on a wrong label, the label an agreement loop would adopt (Section~\ref{sec:analysis}), through agreement and evidence training with a frozen Proposer. On the 44 questions where the detector supports a different answer, agreement training keeps the wrong label in every answer, while evidence training corrects 47 of the 132 answers of three seeds (36\%). On the remaining 25 questions the detector shares the error and nearly all predictions remain wrong (96\% for evidence, 100\% for agreement, measured at 500 updates). For example, in Figure~\ref{fig:two-teachers}g the detector mistakes a tennis-ball basket for a chair.

\textbf{Detector reliability.} Supported questions exist on 13.04\% of evaluation photographs, so
our estimand is conditional on support. Of the 2,191 supported question-answer claims, 239 (10.9\%) are false under
COCO annotations, and 220 of the 1,839 supported sets contain at least one false member: an executable witness is
conditional on correct detections, not a guarantee of truth. A detector-only fallback would score as well as the corrected Solver, so to measure the Solver itself we report
only its raw answers.

The Solver gain survives this noise: a Solver with a frozen Proposer still raises in-domain accuracy from 69.82\% to
79.72\% after 500 updates (Table~\ref{tab:scaling-summary}).

\textbf{Transfer to unseen compositions.} In a split fixed before outcomes were joined, 756 in-domain questions use relation-anchor compositions that never
appear in the teaching data. Relative to the base model, a development variant of the curriculum improves these by
$+10.63\pm0.33$ points, its frozen control by $+10.19\pm0.70$ and the untrained Proposer by $+10.76\pm1.46$, so the
Solver's gain is not confined to taught compositions. That variant's Proposer effect on the unseen stratum is
$+0.35\pm0.67$ and does not isolate a Proposer contribution. With the final method after 8{,}000 updates, the Solver gains $+12.92\pm0.61$ points on these questions and
$+12.35\pm0.72$ with a frozen Proposer (Proposer effect $+0.49\pm0.63$), so the transfer again comes mainly from the targets.

\subsection{Benchmark examples and published gains}
\label{app:examples}
\textbf{Benchmark examples.} Figure~\ref{fig:qual-benchmarks} shows eight benchmark examples (repeating panel~(a) of Figure~\ref{fig:qual-benchmarks-main} alongside seven additional cases, including one unchanged ChartQA item and one CV-Bench failure case). Items are drawn from fixed pools: an item counts as corrected when the base model answers it directly and wrongly and all six trained runs answer it correctly, and as lost in the reverse case. Corrected items outnumber lost ones on CV-Bench (28 against 15) and over the five suites with local images (77 against 68), while the answer to the ChartQA example stays the same.
\definecolor{qualgood}{HTML}{1F9D68}\definecolor{qualbad}{HTML}{D9483E}
\providecommand{\qualok}{\tikz[x=1em,y=1em,baseline=-0.1em]\draw[qualgood,line width=0.8pt,line cap=round,line join=round](0,0.35)--(0.25,0.08)--(0.7,0.62);}
\providecommand{\qualbad}{\tikz[x=1em,y=1em,baseline=-0.1em]\draw[qualbad,line width=0.8pt,line cap=round](0.05,0.05)--(0.6,0.6)(0.05,0.6)--(0.6,0.05);}
\providecommand{\qualcell}[4]{\begin{minipage}[t]{0.242\linewidth}\scriptsize\raggedright
  #1
  \includegraphics[width=\linewidth]{#2}\par\vspace{1pt}
  \parbox[t][2\baselineskip][t]{\linewidth}{\raggedright #3}\par #4\end{minipage}}
\begin{figure}[t]
\centering
\qualcell{{\color{black!60}CV-Bench, relation}\par\vspace{1pt}}{figures/qual/cvbench_1258.jpg}{Where is the car (red) relative to the truck?}{\textcolor{qualbad}{above}\,\qualbad{} $\rightarrow$ \textcolor{qualgood}{below}\,\qualok{}}\hfill\qualcell{{\color{black!60}CV-Bench, count}\par\vspace{1pt}}{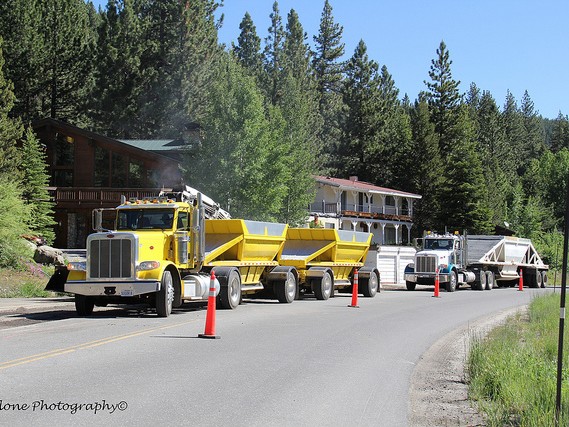}{How many trucks are in the image?}{\textcolor{qualbad}{three}\,\qualbad{} $\rightarrow$ \textcolor{qualgood}{two}\,\qualok{}}\hfill\qualcell{{\color{black!60}MMStar, count}\par\vspace{1pt}}{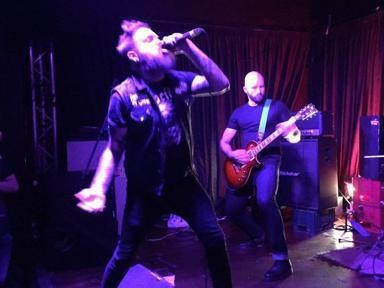}{How many persons are playing guitar in the concert?}{\textcolor{qualbad}{two}\,\qualbad{} $\rightarrow$ \textcolor{qualgood}{one}\,\qualok{}}\hfill\qualcell{{\color{black!60}MMStar, size}\par\vspace{1pt}}{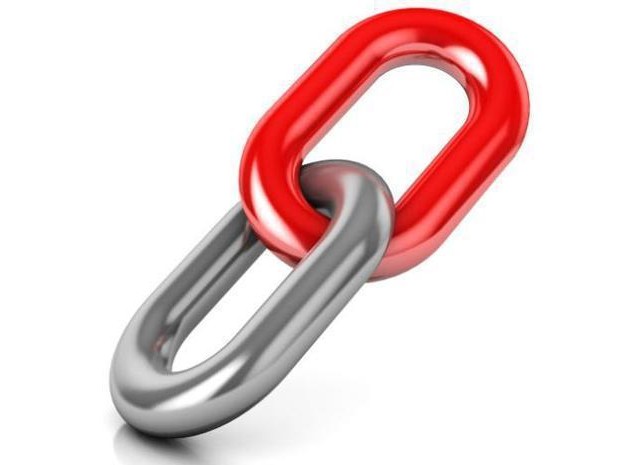}{Are the two hoops in the picture the same size?}{\textcolor{qualbad}{not the same}\,\qualbad{} $\rightarrow$ \textcolor{qualgood}{same}\,\qualok{}}%
\par\vspace{5pt}
\qualcell{{\color{black!60}AI2D, count}\par\vspace{1pt}}{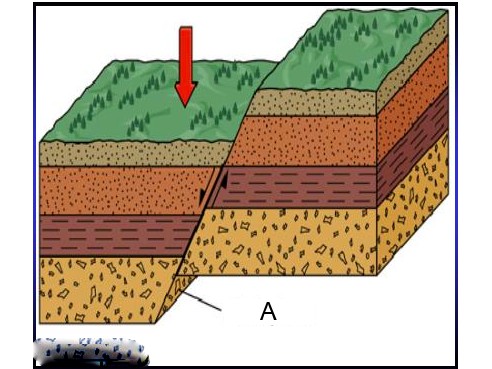}{How many layers are shown?}{\textcolor{qualbad}{eight}\,\qualbad{} $\rightarrow$ \textcolor{qualgood}{four}\,\qualok{}}\hfill\qualcell{{\color{black!60}CV-Bench, depth}\par\vspace{1pt}}{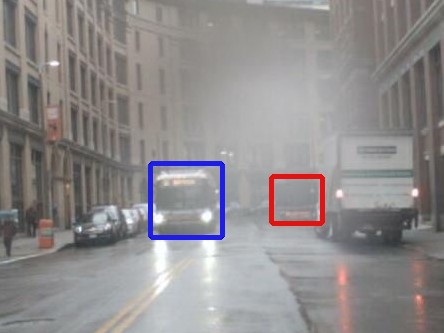}{Closer to the camera: trailer (red) or bus (blue)?}{\textcolor{qualbad}{trailer}\,\qualbad{} $\rightarrow$ \textcolor{qualgood}{bus}\,\qualok{}}\hfill\qualcell{{\color{black!60}ChartQA, unchanged}\par\vspace{1pt}}{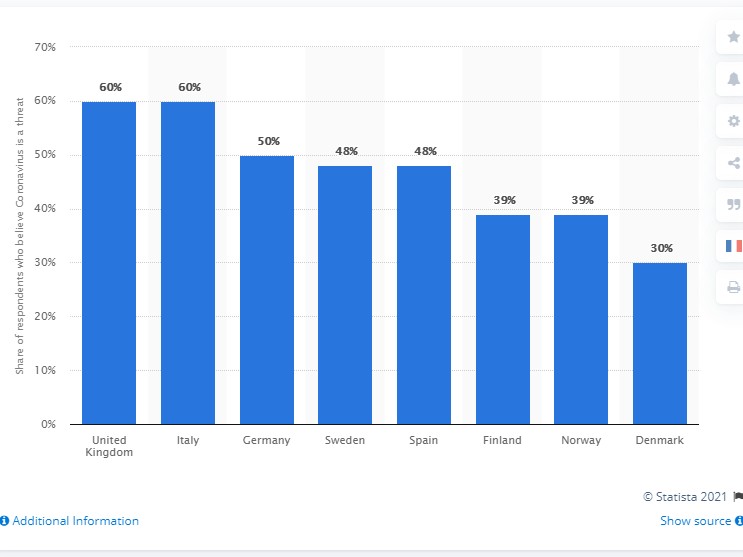}{How many countries have a value above 49\%?}{\textcolor{qualbad}{two}\,\qualbad{} $\rightarrow$ \textcolor{qualbad}{two}\,\qualbad{} {\color{black!60}(answer: three)}}\hfill\qualcell{{\color{black!60}CV-Bench, failure}\par\vspace{1pt}}{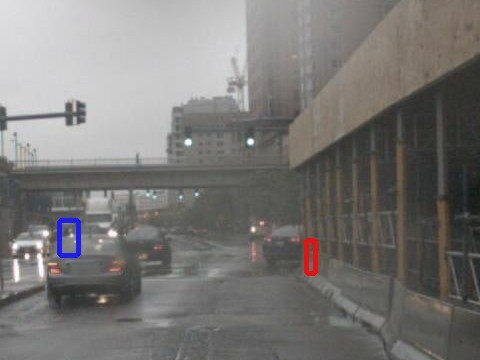}{Closer to the camera: cone (red) or pedestrian (blue)?}{\textcolor{qualgood}{traffic cone}\,\qualok{} $\rightarrow$ \textcolor{qualbad}{pedestrian}\,\qualbad{}}%
\vspace{-2pt}
\caption{\textbf{Extended qualitative comparison across multimodal benchmarks before and after grounded training.} Predictions compare the base Qwen3.5-9B model against all six trained runs (three seeds each with frozen and learned Proposers after 5{,}000 updates). Items are drawn from fixed evaluation pools where corrected cases denote wrong base predictions fixed by all six runs and lost cases denote the reverse. Corrected items outnumber lost ones on CV-Bench (28 vs.\ 15) and across the five suites with local images (77 vs.\ 68), while the out-of-grammar ChartQA example stays unchanged and the last panel illustrates a failure case. Boxes are thickened and depth panels enlarged for visibility.}
\label{fig:qual-benchmarks}
\end{figure}

\textbf{Comparison with published gains.} Other papers use their own evaluation protocols.
For MM-Zero, we subtract the Qwen3-VL-8B Base score from the round-5 score in each column of
Table~\ref{tab:main-results}. Both rows use our pipeline but come from separate runs.
The eleven-benchmark average also includes A-OKVQA (65.61 for MM-Zero and 65.64 for Base),
which is omitted from Table~\ref{tab:published-gains}. The resulting difference is
$74.78-74.88=-0.10$ points.
\providecommand{\sd}[1]{\,{\scriptsize$\pm$#1}}
\providecommand{\stk}[2]{\begin{tabular}[t]{@{}c@{}}#1\\[-2pt]{\scriptsize$\pm$#2}\end{tabular}}
\begin{table}[htbp]
\caption{\textbf{Per-benchmark performance gains over each method's base model (percentage points).} Our curriculum (green) reports mean gains over Base $\pm$ SD across three seeds, reaching $+4.85$ on CV-Bench for Qwen3.5-9B. For MM-Zero ($\ddagger$), values subtract Qwen3-VL-8B Base from round-5 in Table~\ref{tab:main-results} across separate runs (under its judge-based protocol, MM-Zero reports $+6.1$ on MMMU). Best gains per backbone are in bold, excluding MM-Zero and VisPlay (MMMU baseline 23.10). Chart, MathV, MMB, HallB, and CV denote ChartQA, MathVista, MMBench, HallusionBench, and CV-Bench.}
\label{tab:published-gains}
\centering
\small
\setlength{\tabcolsep}{2.5pt}
\begin{tabularx}{\linewidth}{l *{10}{>{\centering\arraybackslash}X}}
\toprule
Method & MMMU & RWQA & Chart & AI2D & MathV & MMB & POPE & HallB & CV & MMStar \\
\midrule
\multicolumn{11}{l}{\textit{Qwen2.5-VL-7B}} \\
\midrule
EvoLMM & $+0.90$ & $+1.2$ & $\mathbf{+2.70}$ & $+0.80$ & $+2.06$ & -- & $+0.8$ & -- & -- & -- \\
VisPlay & $+15.17$ & $+12.15$ & -- & -- & -- & -- & -- & $+25.44$ & -- & -- \\
\rowcolor{oursrow}
Ours & \stk{$\mathbf{+3.07}$}{0.92} & \stk{$\mathbf{+3.09}$}{0.51} & \stk{$+0.44$}{0.65} & \stk{$\mathbf{+2.50}$}{0.11} & \stk{$\mathbf{+3.27}$}{0.29} & \stk{$\mathbf{+4.46}$}{0.47} & \stk{$\mathbf{+1.41}$}{0.31} & \stk{$\mathbf{+3.33}$}{0.15} & \stk{$\mathbf{+4.70}$}{0.26} & \stk{$\mathbf{+3.05}$}{0.26} \\
\midrule
\multicolumn{11}{l}{\textit{Qwen3-VL-8B}} \\
\midrule
MM-Zero$^\ddagger$ & $+0.66$ & $-0.92$ & $-0.68$ & $0.00$ & $+1.70$ & $-0.17$ & $-0.31$ & $-0.84$ & $-0.09$ & $-0.40$ \\
CVPD & -- & $+1.79$ & -- & $+1.32$ & -- & $+1.39$ & -- & -- & $+2.14$ & -- \\
VISE & $+2.57$ & $+0.75$ & $\mathbf{+0.54}$ & $+0.79$ & -- & $+0.75$ & $+0.41$ & -- & -- & -- \\
\rowcolor{oursrow}
Ours & \stk{$\mathbf{+3.25}$}{1.40} & \stk{$\mathbf{+2.39}$}{0.28} & \stk{$+0.32$}{0.34} & \stk{$\mathbf{+2.58}$}{0.09} & \stk{$\mathbf{+2.33}$}{0.32} & \stk{$\mathbf{+4.15}$}{0.51} & \stk{$\mathbf{+1.58}$}{0.27} & \stk{$\mathbf{+2.70}$}{0.18} & \stk{$\mathbf{+4.50}$}{0.33} & \stk{$\mathbf{+3.00}$}{0.29} \\
\midrule
\multicolumn{11}{l}{\textit{Qwen3.5-9B}} \\
\midrule
\rowcolor{oursrow}
Ours & \stk{$\mathbf{+3.41}$}{1.03} & \stk{$\mathbf{+2.91}$}{0.35} & \stk{$\mathbf{+0.40}$}{0.56} & \stk{$\mathbf{+2.65}$}{0.08} & \stk{$\mathbf{+4.13}$}{0.30} & \stk{$\mathbf{+4.80}$}{0.42} & \stk{$\mathbf{+1.60}$}{0.21} & \stk{$\mathbf{+3.16}$}{0.18} & \stk{$\mathbf{+4.85}$}{0.42} & \stk{$\mathbf{+3.20}$}{0.25} \\
\bottomrule
\end{tabularx}
\end{table}

\subsection{Truncation and answer budget}
\label{app:budget}
Short answer limits can end a response before its final answer (Appendix~\ref{app:experimental-details}), and a trained model that answers more concisely is cut off less often. Table~\ref{tab:failures} counts, for each benchmark, the responses that are cut off or cannot be parsed. For MMMU these include the answers for which the official parser falls back to its seeded random choice. Three observations bound the effect of truncation on our gains.
\begin{table}[htbp]
\caption{\textbf{Truncated and unparsed response counts across benchmarks under Table~\ref{tab:evaluation-protocol} limits.} Counts cover the base models of Tables~\ref{tab:main-results} and~\ref{tab:generality} and trained Qwen3.5-9B at 8{,}000 updates (for MMMU, including seeded parser fallbacks, and dashes denote benchmarks not reported in Table~\ref{tab:generality}). Failures are rare on most models and concentrate on MathVista and MMBench for Qwen3.5-9B.}
\label{tab:failures}
\centering\small
\setlength{\tabcolsep}{3pt}
\begin{tabular}{@{}l*{7}{c}@{}}
\toprule
& \multicolumn{7}{c}{Benchmark (number of questions)}\\
\cmidrule(l){2-8}
\multirow{2}{*}{Model} & MMMU & MathVista & MMBench & MMStar & AI2D & CV-Bench & HallB \\
& (900) & (1,000) & (4,329) & (1,500) & (3,088) & (2,638) & (951) \\
\midrule
Qwen2.5-VL-7B & 0 & 12 & 0 & 0 & 0 & 0 & 0\\
Qwen3-VL-8B & 15 & 151 & 3 & 1 & 2 & 0 & 0\\
Qwen3.5-9B & 11 & 335 & 131 & 2 & 1 & 6 & 0\\
\rowcolor{oursrow}
\quad + Ours & 11 & 273 & 56 & 4 & 1 & 7 & 0\\
InternVL3.5-8B & 0 & 1 & 0 & 0 & 0 & --- & 0\\
LLaVA-OneVision-7B & 0 & 1 & 0 & 0 & 0 & --- & 0\\
Gemma3-12B-IT & 19 & 11 & 2 & 8 & 4 & --- & 0\\
\bottomrule
\end{tabular}
\end{table}

\textbf{Truncation matters only where the base model is often cut off.} HallusionBench responses always finish within 16 tokens, MMMU failures are unchanged by training on Qwen3.5-9B (11 $\to$ 11), and the InternVL3.5 and LLaVA-OV base models fail on at most one response per benchmark. Where base failures are rare, they cap the possible effect even if every failed answer became correct after training: at most 1.20 of Qwen2.5-VL-7B's $+3.27$ MathVista points, 1.67 of Qwen3-VL-8B's $+3.25$ MMMU points, and 2.11 and 1.10 of Gemma3-12B-IT's $+4.36$ MMMU and $+5.11$ MathVista points.

\textbf{Where truncation is frequent, the newly finished answers contribute little.} On Qwen3.5-9B (8{,}000 updates), 62 MathVista answers finish only after training, and 11 of them are correct against 7 for the corresponding cut-off base answers, which accounts for $+0.40$ of the $+4.13$-point gain. On MMBench, the answers that newly finish add no fully correct CircularEval group (3, against 4 for the base model). On Qwen3-VL-8B, MathVista cut-offs fall from 151 to about 123, and the newly finished answers add about $+0.20$ of its $+2.33$-point gain.
\begin{table}[htbp]
\caption{\textbf{Robustness of Qwen3.5-9B gains under larger token budgets and direct-answer prompting.} Accuracy (\%) is averaged over three seeds ($\Delta$: Ours minus Base). Gains persist under a 2{,}048-token limit and a 16-token direct-answer prompt, confirming they are not merely due to shorter outputs.}
\label{tab:budget}
\centering\small
\setlength{\tabcolsep}{3pt}
\begin{tabular}{@{}l*{9}{c}@{}}
\toprule
& \multicolumn{3}{c}{MathVista} & \multicolumn{3}{c}{MMBench} & \multicolumn{3}{c}{CV-Bench}\\
\cmidrule(lr){2-4}\cmidrule(lr){5-7}\cmidrule(lr){8-10}
Setting & Base & Ours & $\Delta$ & Base & Ours & $\Delta$ & Base & Ours & $\Delta$\\
\midrule
Limits of Table~\ref{tab:evaluation-protocol} & 53.80 & 57.93 & $+4.13$ & 83.51 & 88.31 & $+4.80$ & 86.16 & 91.01 & $+4.85$\\
2,048-token limit & 64.60 & 67.67 & $+3.07$ & 84.11 & 88.73 & $+4.62$ & 86.85 & 91.43 & $+4.58$\\
Direct-answer prompt & 65.00 & 68.02 & $+3.02$ & 86.17 & 89.72 & $+3.55$ & 86.95 & 91.51 & $+4.56$\\
\bottomrule
\end{tabular}
\end{table}

\textbf{The gains persist when truncation is removed} (Table~\ref{tab:budget}). With a 2{,}048-token limit the base model benefits most on MathVista (53.80 $\to$ 64.60), so the short limit accounts for about 1.1 of the 4.13 points and $+3.07$ remains, while the MMBench and CV-Bench gains are nearly unchanged ($+4.62$ and $+4.58$). A direct-answer prompt, which gives the base model concise answers too, leaves MathVista and CV-Bench similar ($+3.02$, $+4.56$) and lowers the MMBench gain to $+3.55$, so about a quarter of that gain reflects answer format.

\section{Proposer Analyses}
\label{app:proposer-analyses}
This appendix analyzes the learned Proposer: which questions it selects (Appendix~\ref{app:choices}), whether its advantage holds on probes never used to reward it (Appendix~\ref{app:fresh}), how it depends on the number of candidates per image (Appendix~\ref{app:menu}), whether it survives a compute-matched baseline (Appendix~\ref{app:compute}), and the Proposer designs that did not improve on frozen selection during development (Appendix~\ref{app:historical}).

\subsection{Which questions the Proposer selects}
\label{app:choices}
Table~\ref{tab:choices} reports the share of questions with a given property among all compiled candidates and among each Proposer's selections over the 4,000 windows. Relation types change little, while the learned Proposer shifts toward two-anchor questions, rarer anchors and questions the current Solver still answers incorrectly, consistent with Figure~\ref{fig:fork}c. The frozen Proposer's selections stay close to the compiled menus on every property, so these shifts come from learning rather than from the menus.
\begin{table}[htbp]
\caption{\textbf{Structural properties of questions selected by frozen and learned Proposers on Qwen3.5-9B (\%, mean over three seeds).} Unlike the frozen Proposer, which mirrors the 851 compiled candidates, the learned Proposer shifts toward two-anchor questions, rarer anchors, and items the current Solver misses.}
\label{tab:choices}
\centering\small
\setlength{\tabcolsep}{5pt}
\begin{tabular}{@{}lccc@{}}
\toprule
Question property & Compiled menus & Frozen & Learned\\
\midrule
\multicolumn{4}{@{}l}{\textit{Relation}}\\
Horizontal relation ``left of'' (vs.\ ``right of'') & 50.65 & 50.38 & 52.13\\
Vertical relation ``above'' (vs.\ ``below'') & 48.06 & 48.44 & 49.27\\
\multicolumn{4}{@{}l}{\textit{Anchors}}\\
Two named anchors & 38.90 & 39.37 & 45.81\\
Anchor among the four most frequent categories & 55.46 & 54.92 & 47.29\\
\multicolumn{4}{@{}l}{\textit{Answers}}\\
More than one supported answer ($|W|>1$) & 8.81 & 9.06 & 7.64\\
Current Solver answers outside $W$ & --- & 15.31 & 23.74\\
\bottomrule
\end{tabular}
\end{table}

\subsection{Generalization beyond the reward probes}
\label{app:fresh}
To test generalization beyond the 64 probes, we evaluate greedy accuracy against detector-supported sets $W$ after 8{,}000 updates on 758 fresh probes from 107 unseen probe photographs (Table~\ref{tab:fresh}). Most of the advantage transfers, while the narrower margin suggests mild probe overfitting (Section~\ref{sec:limitations}).
\begin{table}[htbp]
\caption{\textbf{Generalization of the learned Proposer advantage to held-out fresh probes on Qwen3.5-9B (8{,}000 updates, detector-supported accuracy in \%, mean $\pm$ SD over three seeds).} Most of the paired gain over frozen selection transfers from the 64 reward probes ($+3.65$) to 758 fresh probes from 107 unseen images ($+2.07$).}
\label{tab:fresh}
\centering\footnotesize\renewcommand{\arraystretch}{0.95}
\setlength{\tabcolsep}{5pt}
\begin{tabular}{@{}lcc@{}}
\toprule
& Reward probes & Fresh probes\\
& (64 questions) & (758 questions)\\
\midrule
Frozen Proposer & $82.81\pm1.56$ & $81.97\pm0.59$\\
\rowcolor{oursrow}
Ours (paired progress) & $86.46\pm0.90$ & $84.04\pm0.87$\\
Ours $-$ frozen (paired) & $+3.65\pm0.90$ & $+2.07\pm0.65$\\
\bottomrule
\end{tabular}
\end{table}

\subsection{Effect of menu size}
\label{app:menu}
The main experiments use two to four verified candidates per image. To test whether this small menu limits learned selection, we rerun the frozen and learned Proposers with $K=3,5$ and $7$ verified candidates per image, on the same set of images with at least seven compiled candidates (nested menus), the same probes and the same schedule (8{,}000 updates, three seeds, Table~\ref{tab:menu}). The learned Proposer's advantage grows with menu size, while frozen selection changes little: the small menus of the main experiments bound, rather than create, its effect.
\begin{table}[htbp]
\caption{\textbf{Effect of candidate menu size on the learned Proposer's in-domain gain (Qwen3.5-9B, mean $\pm$ SD over three seeds).} Expanding the number of verified candidates per image from $K=3$ to $K=7$ steadily widens the paired advantage of learned selection over a frozen Proposer ($+2.21$ to $+3.44$ points, Appendix~\ref{app:estimand}), while frozen accuracy remains nearly constant.}
\label{tab:menu}
\centering\footnotesize\renewcommand{\arraystretch}{0.95}
\setlength{\tabcolsep}{5pt}
\begin{tabular}{@{}lccc@{}}
\toprule
Candidates per image & Frozen & Learned & Learned $-$ frozen (paired)\\
\midrule
$K=3$ & $82.36\pm0.78$ & $84.61\pm1.27$ & $+2.21\pm0.60$\\
$K=5$ & $82.42\pm0.71$ & $85.32\pm1.12$ & $+2.86\pm0.49$\\
$K=7$ & $82.27\pm0.90$ & $85.75\pm1.30$ & $+3.44\pm0.47$\\
\bottomrule
\end{tabular}
\end{table}

\subsection{Compute-matched baseline}
\label{app:compute}
Single-branch fine-tuning on detector answers with a frozen Proposer costs about half as much per committed update as our paired procedure (Appendix~\ref{app:natural-conjunction}). Table~\ref{tab:compute} trains it to 16,000 committed updates, matching our wall-clock. Doubling the single-branch budget adds little, and at equal wall-clock our method remains clearly ahead, so the Proposer's gain does not come from the extra compute of the paired trials.
\begin{table}[htbp]
\caption{\textbf{Equal-wall-clock compute comparison against single-branch fine-tuning on Qwen3.5-9B (four LUMI GCDs per run, three seeds).} Accuracy is in \%, paired contrasts in percentage points, and Avg.\ is the eleven-benchmark mean (Table~\ref{tab:main-results}). Doubling single-branch updates to 16{,}000 (84.4 vs.\ 85.6~h) leaves paired-progress credit ahead by $+1.92$ in-domain and $+1.24$ on benchmarks.}
\label{tab:compute}
\centering\footnotesize\renewcommand{\arraystretch}{0.95}
\setlength{\tabcolsep}{5pt}
\begin{tabular}{@{}lrrrr@{}}
\toprule
Arm & Updates & Wall-clock (h) & In-domain & Avg.\\
\midrule
Single-branch, frozen Proposer & 8,000 & 42.2 & 82.15 & 77.26\\
Single-branch, frozen Proposer & 16,000 & 84.4 & 82.67 & 77.37\\
\rowcolor{oursrow}
Ours (paired progress) & 8,000 & 85.6 & 84.63 & 78.61\\
\multicolumn{3}{@{}l}{Ours $-$ single-branch, 16,000 updates (paired)} & $+1.92\pm0.38$ & $+1.24\pm0.12$\\
\bottomrule
\end{tabular}
\end{table}

\subsection{Development negatives}
\label{app:historical}
Table~\ref{tab:development-negative} records the Proposer designs evaluated while developing the curriculum. These studies
differ in population and budget and are not directly comparable. None improves on frozen or uniform selection:
matching the learned Proposer's question-family frequencies explains its behavior without better choices within a
family, a cross-fitted reducible-loss screen \citep{mindermann2022rho} found a consistent best question on only 9 of 64
photographs, and two continuation recipes lowered accuracy in every arm, frozen and uniform included. Earlier detector
screens led to positive-only support: a fallback-only control matched the gains of a joint verifier, and 14 of 135
supported answers were false.
\begin{table}[htbp]
\caption{\textbf{Alternative Proposer designs evaluated during development (mean $\pm$ SD in pp).} We report each variant's Proposer effect against its control and Solver change against its reference (Start: continuation checkpoint, $>0$: unquantified gain, dashes: unmeasured). Although cohorts and budgets vary, none improves over frozen or uniform selection, motivating paired-progress credit.}
\label{tab:development-negative}
\centering\footnotesize\renewcommand{\arraystretch}{0.95}
\setlength{\tabcolsep}{4pt}
\begin{tabular}{@{}lrlrl@{}}
\toprule
& \multicolumn{2}{c}{Proposer effect} & \multicolumn{2}{c}{Solver change} \\
\cmidrule(lr){2-3}\cmidrule(lr){4-5}
Design & $\Delta$ (pp) & vs. & $\Delta$ (pp) & vs.\\
\midrule
Wider probe coverage & $-0.82\pm1.09$ & Frozen & --- & --- \\
Continued Proposer updates & $-0.07\pm0.66$ & Frozen & $>0$ & Base \\
Supported-answer deficit credit & $+0.04\pm1.06$ & Frozen & $+10.42\pm0.39$ & Base \\
Trained Proposer & $-0.33\pm1.87$ & Untrained & $+10.35\pm0.74$ & Base \\
Importance-corrected sampling & $+0.11\pm0.16$ & Frozen & $-1.60\pm0.36$ & Start \\
Repeated batches & $+0.22\pm0.44$ & Fresh batches & $-1.61\pm0.59$ & Start \\
\bottomrule
\end{tabular}
\end{table}

\end{document}